\documentclass[12pt]{article}

\usepackage{float}
\usepackage{arxiv_package}
\usepackage{placeins}
\usepackage{pdflscape}
\usepackage{longtable}
\usepackage[normalem]{ulem}
\usetikzlibrary{calc,patterns}

\floatstyle{ruled}
\newfloat{algorithm}{t}{loa}
\floatname{algorithm}{Algorithm}
\newcounter{algline}
\newenvironment{algbody}{%
  \setcounter{algline}{0}%
  \begin{list}{\arabic{algline}.}{\usecounter{algline}%
    \setlength{\leftmargin}{2em}\setlength{\itemsep}{4pt}%
    \setlength{\parsep}{1pt}\setlength{\topsep}{4pt}}%
}{\end{list}}

\newcommand{\Prob}{\mathbb{P}}
\newcommand{\1}{\mathbf{1}}
\newcommand{\calF}{\mathcal{F}}

\newcommand{\ThetaSet}{\Theta}

\newcommand{\Alt}{\mathrm{Alt}}
\newcommand{\KL}{\mathrm{KL}}
\newcommand{\kl}{\mathrm{kl}}
\newcommand{\DLF}{D^{\mathrm{LF}}}
\newcommand{\wLF}{w^{\mathrm{LF}}}

\newcommand{\Tstar}{T^{\star}}
\newcommand{\Dstar}{D^{\star}}
\newcommand{\SigK}{\Sigma_K}
\newcommand{\htheta}{\hat{\theta}}

\newcommand{\ha}{\hat{a}}

\newcommand{\astar}{a^{\star}}
\newcommand{\Pwin}{P}

\newcommand{\IG}{I}
\newcommand{\logpart}{A}          
\newcommand{\suf}{T}              
\newcommand{\norm}[1]{\left\|#1\right\|}

\newcommand{\algname}{\texttt{Track-and-Stop-P}}

\hypersetup{
  colorlinks=true,
  linkcolor=blue,
  citecolor=blue,
  urlcolor=magenta
}

\title{\vspace{-25pt} Best Arm Identification via Winner Probability}
\author{Le Yang\thanks{School of Physical \& Mathematical Sciences, Nanyang Technological University.}
\quad and \quad 
Yao Zhang\thanks{Department of Statistics and Data Science, National University of Singapore.}}

\begin{document}
\maketitle

\begin{abstract}

We study fixed-confidence best-arm identification (BAI) in
multi-armed bandits, where the best arm is the one most likely to yield
the largest reward in a comparison with one draw per arm.
Changing the distribution of an arm that rarely wins can reverse the
ranking of the leading arms.
We derive a lower bound on the expected sample size for this
task and use the associated information rate to design Track-and-Stop-P
for reward distributions in regular exponential
families with compact parameter sets. The algorithm allocates samples using a local Fisher approximation and stops
using a certified lower bound on the full Kullback--Leibler projection.
Under regularity conditions, it stops almost surely and identifies the
best arm with probability at least \(1-\delta\). As \(\delta\) tends to
zero, its almost-sure sample-size upper bound has leading term
\(\log(1/\delta)\) divided by the exact information rate attained by
the local Fisher allocation. For Gaussian arms, suppose the two leaders have different variances and
their winner-probability gap $\Delta$ tends to zero, while the other
arms remain separated from first place. At fixed confidence, every
valid procedure needs at least on the order of $\Delta^{-2}$
observations in expectation from each arm, even those far from first
place. In this regime, the Fisher allocation has a closed form, and
the ratio of its information rate to the optimal rate tends to one.
In our experiments, two sampling rules based on classical BAI methods
sample nonleading arms infrequently and tend to underestimate the gap
in winning chances between the leaders.
Track-and-Stop-P gives these arms a
larger share of samples than either rule and stops earlier on
average than uniform sampling.
\end{abstract}

\section{Introduction}
Classical best-arm identification (BAI) is a central
pure-exploration problem in multi-armed bandits. The learner samples one
arm at a time to identify the arm with the largest mean reward
\citep{even2002pac,bubeck2009pure,audibert2010best}.
For example, an A/B test may aim to select the website design
with the highest conversion rate \citep{kaufmann2014abtesting}, and a
simulation study may aim to select the operating policy with the lowest
average cost \citep{hong2021review}.
The mean is a natural criterion in these applications because it
captures how an option performs on average over repeated use. Existing
BAI theory gives lower bounds on the expected number of observations
needed to identify the best arm with a given level of confidence
\citep{kaufmann2016complexity} and provides methods that can approach
these bounds \citep{garivier2016optimal}.

However, the arm with the largest mean can differ from the arm most
likely to win. Suppose we want to pick the winner of a race in which
runners are timed separately and
the fastest time wins. For each practice run, we choose one runner to
time. In the race, each runner has one attempt. If the race times are
independent draws from the same distributions as the practice times,
we should pick the runner most likely to record the fastest time.
For a numerical example, consider five independent Gaussian arms
$Y_i \sim \mathcal{N}(\mu_i,\sigma_i^2)$ with mean vector
$\mu=(0.5,\,0.4,\,-0.1,\,-0.4,\,-0.7)$
and variance vector
$\sigma^2=(0.01,\,2.25,\,1.00,\,1.21,\,2.25)$.
The corresponding winner probabilities are
$(P_1,P_2,P_3,P_4,P_5)\approx(0.240,\,0.377,\,0.148,\,0.108,\,0.127)$.
Although arm~1 has the largest mean, arm~2 has the largest
probability of producing the maximum score.
The same question arises when the goal is to pick the winner of a
single comparison. For example, we may want to predict which company
will win a contract or which advertisement will perform best in a
test. A few unusually good results can give one option the highest
average, even when a more consistent option is more likely to win.

More generally, BAI asks which of $K$ candidate arms to select.
Mean-based BAI seeks the arm with the largest mean reward.
Quantile-based BAI seeks the arm with the largest value of a specified
reward quantile. Each quantity depends only on the reward distribution
of the arm being evaluated. Under either criterion, the ranking of two
arms stays the same when a third arm's distribution changes. The probability of beating every other arm depends on all their
reward distributions. Changing a third arm can therefore reverse the
ranking of the two arms being compared.

\vspace{-5pt}
\paragraph{Winner-probability BAI.}
Let $Y_k$ be a reward drawn from arm $k$. Assume that
the rewards $Y_1,\ldots,Y_K$ are independent.
The \emph{winner probability} of arm $k$ is
the probability that its reward is larger than
all the others in this comparison.
\begin{equation}
P_k := \mathbb{P}~\Big\{
  Y_k > \max_{j\ne k} Y_j
\Big\}.
\label{eq:winner-prob}
\end{equation}
We aim to identify the arm with the largest
winner probability.
Let $f_k$ and $F_k$ be the density and distribution
function of the reward from arm $k$. Then
\[
P_k = \int f_k(y)\prod_{j\ne k}F_j(y)\,dy .
\]
Changing one arm's reward distribution can therefore
affect its own winner probability and those of
other arms.
When the arms differ only in location, the arm with the largest
location is the most likely winner. To see why, write $Y_k=\eta_k+\varepsilon_k$, where the errors are independent and
share a continuous density that is positive on $\mathbb R$. Two arms with
equal locations have equal winner probabilities by symmetry. Raising the
location of one strictly increases its chance of winning and decreases the other's.
Thus winner probability ranks the arms by $\eta_k$. Any fixed reward quantile
gives the same order, as does the mean when it exists. In particular, for Gaussian
arms with a common variance, identifying the largest mean also identifies
the most likely winner \citep{kaufmann2016complexity,garivier2016optimal}.

When the two rankings differ, a sampling rule designed to
identify the largest mean may overlook arms that affect the winner probabilities.
For example, the lower and upper confidence bound (LUCB) algorithm
\citep{kalyanakrishnan2012pac} samples the arm with the highest
estimated mean and, among the other arms, the one
with the highest upper confidence bound on its mean.
In winner-probability BAI, we may need to keep sampling an arm even
after ruling it out as the most likely winner. Its reward distribution
can still affect which of the two leading arms is more likely to win.
The LUCB-based rule (LUCB-P) and the Bayesian top-two rule (BT2-P)
studied here may sample nonleading arms less often than uniform sampling
does. If one of these arms affects the ranking, sampling it too rarely
can delay stopping.

\begin{figure}[t]
    \centering
    \hspace{-10pt}
    \includegraphics[width=0.95\textwidth]{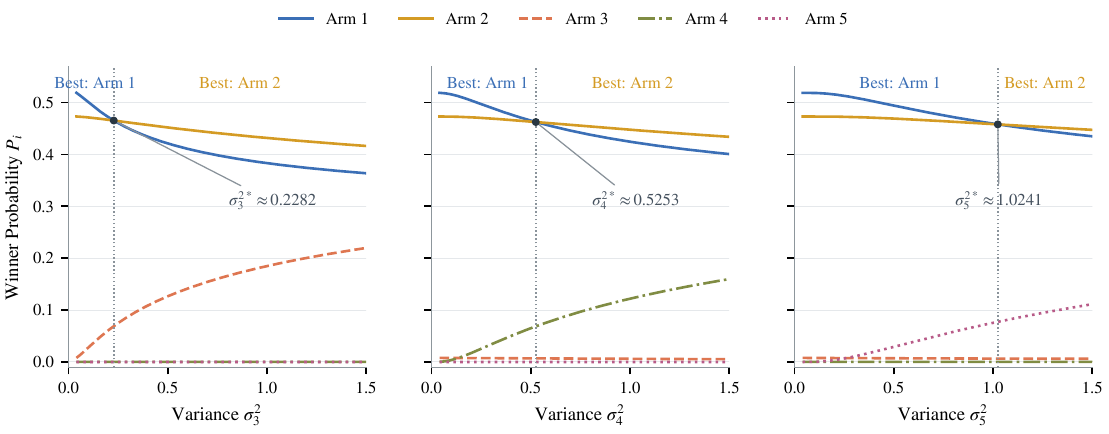}
    \caption{Winner probabilities as one arm's variance increases.
Each panel increases the variance of one arm (arm~3, 4, or~5) and
holds all other parameters fixed. The curves show the winner
probabilities $P_i$. The dotted line marks where $P_1=P_2$.
    }
    \label{fig:coupling}
\end{figure}

Figure~\ref{fig:coupling} illustrates this difficulty
with five independent Gaussian arms. We use the means
from the earlier example and start with variances
$(0.04,\,2.25,\,0.04,\,0.04,\,0.04)$.
Each panel increases the variance of one arm (arm~3, 4,
or~5) and holds all other parameters fixed. As that
variance increases, the arm with the highest winner
probability changes from arm~1 to arm~2. In the left panel, arms~1 and~2 have the same distributions on both
sides of the crossing. Only the variance of arm~3 changes, so distinguishing
the two cases requires observations from arm~3.

In mean-based BAI, Track-and-Stop decides which arms
to sample and when to stop by comparing the fitted
model with alternatives in
which another arm has a mean at least as large as the
current leader's \citep{garivier2016optimal}.
We build on this approach by choosing sampling weights that maximize a local approximation to the minimum weighted Kullback--Leibler (KL) divergence over alternatives.
In the left panel of Figure~\ref{fig:coupling},
the weighted KL divergence between the
models on opposite sides of the crossing line
is zero if arm~3 has zero sampling weight. An allocation
that distinguishes these models must therefore give
arm~3 a positive weight. The stopping rule uses the
same alternatives to decide when there is enough
evidence to stop.

The main computational difficulty is finding the
closest alternative for a given set of sampling weights.
Let $\widehat a$ be the arm with the largest winner
probability in the fitted model, and let $m$ be
another arm. The search considers alternative
models $\lambda$ in which
$P_m(\lambda)\ge P_{\widehat a}(\lambda)$.
A search that varies only arms $\widehat a$ and $m$
can miss alternatives like the one in the left panel
and overestimate the smallest weighted KL divergence.
In mean-based BAI, it suffices to vary the two arms being
compared. For Gaussian arms with known variances and means in intervals,
the KL cost is quadratic and the mean constraint is linear, so this
two-arm problem is convex.
In winner-probability BAI,
this search can involve every arm, and the set of
alternative models need not be convex. The stopping
rule must also account for every model in which another
arm is at least as likely to win as the current choice.

In this article, we first formulate fixed-confidence winner-probability BAI and, under the stated assumptions, derive an instance-dependent lower bound on the expected number of observations needed to identify the winner with error probability at most $\delta$. A method that
approaches this bound uses nearly as few observations as any valid
method can.
We then propose \algname{}, which uses a local Fisher (LF) approximation
to choose sampling weights. It stops when a certified lower bound on the
minimum cumulative KL cost over all alternatives reaches a calibrated
threshold.
Calibration bounds the probability of an incorrect stop by $\delta$.
Theorems~\ref{thm:pac} and~\ref{thm:asconvergence} give almost-sure
termination and a logarithmic sample-size bound under conditions on the
information rate, the accuracy of the stopping statistic, and the threshold.
For Gaussian instances that approach a tie for first place
between two arms with different variances, we derive the Fisher
allocation in closed form and show that its information rate
approaches the optimum in relative terms.

Our experiments show that two direct adaptations of classical BAI
methods undersample nonleading arms and underestimate the gap between
the leaders' winner probabilities. In a Gaussian example
with unknown variances and in a lognormal example, \algname{} uses
fewer observations on average than uniform sampling. The lognormal
example uses simulated service times from distributions fitted to
data from the Technion ``Anonymous Bank'' call-center records.
In a Gaussian example with known variances,
where the arm with the largest mean is also the most likely to win,
\algname{} remains competitive with classical BAI methods.

\section{Related work}
\label{sec:related}

Classical best-arm identification (BAI) seeks to
identify the arm with the largest mean reward
\citep{bubeck2009pure}. Early methods remove arms
from consideration as more data are collected.
These include Successive Elimination \citep{even2002pac},
Successive Rejects \citep{audibert2010best}, and
Sequential Halving and Exponential-Gap Elimination
\citep{karnin2013almost}. Methods such as LUCB
\citep{kalyanakrishnan2012pac}, KL-LUCB
\citep{kaufmann2013information}, lil'UCB
\citep{jamieson2014lil}, and UGapE \citep{gabillon2012best}
use confidence bounds to guide sampling.
In mean-based BAI, comparing two arms requires
information only about their means. Once an arm is
ruled out as having the largest mean, the learner
can focus on the remaining arms. In winner-probability BAI, sampling an arm already ruled out as
the winner can still help distinguish the leading arms.

For fixed-confidence BAI, \citet{kaufmann2016complexity}
used a change of measure to derive lower bounds on the
expected number of observations. For mean-based BAI in
one-parameter exponential families, \citet{garivier2016optimal}
characterized the lower bound by weighted KL divergences
to alternative models. Their Track-and-Stop algorithm
uses this bound to choose sampling proportions and
a generalized likelihood-ratio test to decide when
to stop. Other methods include top-two sampling with
a sequential probability ratio test \citep{mukherjee2023sprt}
and top-two Thompson sampling, which uses draws from
a posterior distribution \citep{russo2020simple,shi2026top}.
General methods for pure exploration also use alternative
models to guide sampling \citep{degenne2019games}.
In mean-based BAI with independent arms, the search for
an alternative can be limited to the two arms being
compared, even for Gaussian rewards with unknown variances
\citep{jourdan2023unknownvariances}. For winner probability,
the search can involve all the arms, and the set of
alternatives need not be convex. Our method uses an approximation to choose which
arms to sample and considers the full set of alternatives
when deciding when to stop.
Ranking and selection targets the system with the largest mean.
Methods aim to maximize the probability of correct selection
\citep{chen2000simulation,li2023convergence}. Sequential methods can
guarantee a prescribed probability given a minimum mean gap
\citep{kim2001fully}. We seek the arm most likely to yield the largest
reward in one independent draw per arm.

Other bandit problems use criteria besides the mean.
Mean--variance methods consider both the mean reward and
its variance \citep{yu2013sample,zhu2020thompson,tan2022survey}.
Quantile-based BAI compares the arms at a specified
reward quantile \citep{szorenyi2015qualitative,david2016pure,
zhang2021quantile,nikolakakis2021quantile,howard2022sequential,
lau2025quantile}. Extreme
bandits seek very large rewards, for example by maximizing
the best reward obtained over a series of pulls
\citep{cicirello2005max,baudry2022efficient,bhatt2022extreme}. In all cases, the criterion for each
arm uses only that arm's reward distribution. 
Our goal is to identify the arm with the largest winner probability.

In dueling bandits, the learner observes the outcomes
of comparisons between pairs of arms
\citep{yue2009interactively,yue2012k,lekang2019simple,
bengs2021preference}. Related work on comparisons among
more than two arms observes the winner or a ranking of
a chosen subset \citep{saha2019battling}. In our setting,
the learner observes a reward from a single arm at each
round. The goal is to identify the arm most likely to
win when all arms are compared.
An arm can be favored in each of its pairwise comparisons,
while another arm is most likely to win a comparison
of all the arms. For example, consider five independent
Gaussian arms with means $(1.00,\,0.95,\,0.90,\,0.85,\,0.80)$
and standard deviations
$(0.10,\,0.10,\,0.10,\,0.30,\,0.55)$.
Arm~1 is the Condorcet winner because it beats each
other arm with probability greater than one half.
For instance, $\mathbb{P}(Y_1>Y_5)\approx 0.640$.
When all five arms are compared, arm~5 is most likely to win,
with winner probability $P_5\approx0.301$ compared with $P_1\approx0.279$
for the pairwise winner.

\section{Fixed-confidence winner identification}

\subsection{Problem formulation}
\label{sec:formulation}
There are $K\ge 2$ arms, indexed by $[K]=\{1,\ldots,K\}$.
Arm $k$ has an unknown continuous reward distribution
$\nu_k$ on $\mathcal Y\subseteq\mathbb R$. Let
$Y_{k,t}\sim\nu_k$ be the reward that would be observed
if arm $k$ were selected in round $t$. The rewards
$Y_{k,t}$ are mutually independent across arms and rounds.
Let $U$ be the learner's random seed. Its distribution is
fixed across instances, and it is independent of the rewards.
For a deterministic strategy, $U$ is constant. The information
available before round $t$ is
\(
  \calF_{t-1}
  :=\sigma(U,A_1,Y_{A_1,1},\ldots,A_{t-1},Y_{A_{t-1},t-1}),
\)
with $\calF_0=\sigma(U)$.
In round $t$, the learner chooses an $\calF_{t-1}$-measurable
arm $A_t\in[K]$ and observes $Y_{A_t,t}$. The number of
observations from arm $k$ before round $t$ is
$N_k(t)=\sum_{s=1}^{t-1}\1\{A_s=k\}$. Write
$N(t)=(N_1(t),\ldots,N_K(t))$ for the vector of counts.

We assume that the reward distributions of all arms belong to the same continuous regular exponential family $\{\nu_\xi:\xi\in\ThetaSet\}$.
Its density with respect to a base measure $\mu$ on the
common support $\mathcal Y$ is denoted by 
\begin{equation}
  f(y;\xi)
  =\exp\!\left\{
    \langle\xi,\suf(y)\rangle-\logpart(\xi)
  \right\},
  \label{eq:reward-density}
\end{equation}
where $\ThetaSet\subseteq\mathbb R^d$ is the natural parameter space and
$\suf$ is the sufficient statistic, and
\begin{equation}
  \logpart(\xi)
  = \log\int_{\mathcal Y}
    \exp\!\left\{\langle\xi,\suf(y)\rangle\right\}\,d\mu(y)
  \label{eq:log-partition}
\end{equation}
is the log-partition function that makes $f(\cdot;\xi)$ integrate to one.
For every $k\in[K]$, $\theta_k$ belongs to the same
compact set of admissible arm parameters
$\ThetaSet_{\mathrm{c}}\subset\operatorname{int}(\ThetaSet)$.
We assume that the Fisher information
$\IG(\xi)=\nabla^2\logpart(\xi)$ is positive definite
on $\ThetaSet_{\mathrm{c}}$.
Let $\ThetaSet_0=\ThetaSet_{\mathrm{c}}^K$ be the joint parameter space.
An instance is
$\theta=(\theta_1,\ldots,\theta_K)\in\ThetaSet_0$,
with $\nu_k=\nu_{\theta_k}$ for each arm $k$.
Write $\Prob_\theta$ and $\E_\theta$ for probability and
expectation under this instance. 
Let $\Pwin_k(\theta)$ be
the winner probability in \eqref{eq:winner-prob} under
$\theta$. Let $F(\cdot;\xi)$ be the distribution
function of $\nu_\xi$. Conditioning on $Y_k$ and using independence gives
\begin{equation}
  \Pwin_k(\theta)
  =
  \int_{\mathcal Y}
  f(y;\theta_k)
  \prod_{j\neq k}F(y;\theta_j)
  \,d\mu(y).
  \label{eq:winner-prob-int}
\end{equation}
The maximum reward is unique almost surely, so the winner
probabilities sum to one. Let $\ThetaSet_0^\star$
be the subset of $\ThetaSet_0$ on which a single arm
has the largest winner probability. Write $a^\star(\theta)$
for that arm. Other arms may have equal winner probabilities.

A best-arm identification strategy specifies a sampling rule,
a stopping time $\tau$ for $(\calF_t)$, and an
$\calF_\tau$-measurable recommendation $\widehat a_{\mathrm{out}}\in[K]$.
The strategy collects one observation per round, so $\tau$
is also the total sample size when it stops.

\begin{definition}[$\delta$-PAC strategy]
For $\delta\in(0,1)$, let $\tau_\delta$ be the stopping time and
$\widehat a_{\mathrm{out}}$ the arm reported at this error level.
The strategy is \emph{$\delta$-PAC}
if, for every $\theta\in\ThetaSet_0^\star$,
\begin{equation}
  \Prob_\theta(\tau_\delta<\infty)=1,
  \qquad
  \Prob_\theta\!\left(
    \widehat a_{\mathrm{out}}\ne a^\star(\theta)
  \right)\le\delta.
  \label{eq:delta-pac-general}
\end{equation}
\end{definition}

For fixed $\theta$ and $\delta$, the sample size can
vary across runs because the stopping decision
depends on the observed rewards. We measure the
sampling cost at $\theta$ by the expected sample size
$\E_\theta[\tau_\delta]$.
This cost can differ across instances at the same
error tolerance. We seek to keep it small while
meeting the $\delta$-PAC guarantee.
How small can the expected sample size be at a given
instance and error tolerance?

\subsection{Lower bound on expected sample size}
\label{sec:lb}

To achieve \eqref{eq:delta-pac-general},
a strategy must collect enough information to distinguish
the true instance from models with a different winner.
This comparison gives a lower bound on the expected number
of observations. It also gives a target for how to divide
those observations among the arms, which guides the sampling
rule in Section~\ref{sec:algorithm}.

\emph{Alternative models.}
Fix $\theta\in\ThetaSet_0^\star$ and write
$\theta'=(\theta_1',\ldots,\theta_K')\in\ThetaSet_0$
for an alternative instance.
For each challenger $m\ne a^\star(\theta)$, define
\[
\Alt_m(\theta)=\{\theta'\in\ThetaSet_0:
\Pwin_m(\theta')\ge\Pwin_{a^\star(\theta)}(\theta')\}. 
\]
These are the models under which arm $m$ is at least as
likely to win as arm $a^\star(\theta)$. Taking the union
over all challengers gives the \emph{weak alternative set}
\[
\Alt(\theta)=\bigcup_{m\ne a^\star(\theta)}\Alt_m(\theta).
\]
\emph{Information from a sampling allocation.}
For arm $k$, the KL divergence
$\KL(\nu_{\theta_k},\nu_{\theta_k'})$ is the expected
log of the density ratio $f(Y;\theta_k)/f(Y;\theta_k')$
when $Y\sim\nu_{\theta_k}$. A larger divergence means
that an observation from arm $k$ gives stronger evidence,
on average, for $\theta$ over $\theta'$. Using the log-partition function
$\logpart$ in \eqref{eq:log-partition}, we have
\begin{equation}
  \KL(\nu_{\theta_k},\nu_{\theta_k'})
  = \logpart(\theta_k')-\logpart(\theta_k)
    -\bigl\langle\theta_k'-\theta_k,\nabla\logpart(\theta_k)\bigr\rangle.
  \label{eq:one-arm-kl}
\end{equation}
An allocation $w=(w_1,\ldots,w_K)\in\SigK$
specifies the fraction $w_k$ of observations from arm $k$,
where $\SigK=\{w\in[0,1]^K:\sum_{k=1}^K w_k=1\}$.
For a given alternative $\theta'$, we weight the KL
divergence for arm $k$ by $w_k$ and sum over the arms.
When the data come from $\theta$ and the arms are sampled
in proportions $w$, this sum is the expected log-likelihood
ratio per observation in favor of $\theta$ over $\theta'$.
We seek the weak alternative that is hardest to distinguish
from $\theta$ given the allocation proportion $w$. The \emph{information rate}
is the smallest weighted KL divergence over the weak alternative set:
\begin{equation}
  D(w,\theta)
  :=
  \inf_{\theta'\in\Alt(\theta)}
  \sum_{k=1}^K
  w_k\KL(\nu_{\theta_k},\nu_{\theta_k'}).
  \label{eq:exact-information-rate}
\end{equation}
This minimization is called the \emph{information projection}
onto the weak alternative set $\Alt(\theta)$. We call a
model attaining the minimum a \emph{least favorable
alternative} for $w$.

Maximizing $D(w,\theta)$ over allocation proportions gives the best
information rate against the least favorable alternative.
We write this rate and its reciprocal as
\[
  \Dstar(\theta)=\sup_{w\in\SigK}D(w,\theta),
  \qquad
  \Tstar(\theta)=\frac{1}{\Dstar(\theta)}.
\]
If $\Dstar(\theta)=0$, we set $\Tstar(\theta)=+\infty$.
We call $\Tstar(\theta)$ the \emph{characteristic time}.
At an allocation that attains $\Dstar(\theta)$, $n$
observations give an expected log-likelihood ratio of
$n\Dstar(\theta)$ against a least favorable weak alternative.
One unit of expected log-likelihood ratio therefore
corresponds to $\Tstar(\theta)$ observations at this rate.

\emph{Lower bound.}
We define the \emph{strict alternative set} of $\theta$ as
\[
  \Alt^\circ(\theta)=\{\theta'\in\ThetaSet_0^\star:
  a^\star(\theta')\ne a^\star(\theta)\}.
\]
Each model in this set has a unique winner different
from $a^\star(\theta)$.
The two sets agree on every model with a unique winner,
so $\Alt^\circ(\theta)=\Alt(\theta)\cap\ThetaSet_0^\star$.
The weak set $\Alt(\theta)$ also includes models with a nonunique
winner.
Let $D^\circ(w,\theta)$ be the information rate in
\eqref{eq:exact-information-rate} with $\Alt^\circ(\theta)$
in place of $\Alt(\theta)$. Its characteristic time is
$T^\circ(\theta)=1/\sup_{w\in\SigK}D^\circ(w,\theta)$.
The weak set gives more models over which to minimize,
so $D(w,\theta)\le D^\circ(w,\theta)$ for every $w$.
Maximizing over $w$ preserves this inequality, and taking
reciprocals gives $\Tstar(\theta)\ge T^\circ(\theta)$.
The next assumption ensures that the two rates agree. 
\begin{assumption}
\label{asm:alternative-closure}
For $\theta\in\ThetaSet_0^\star$, let $\overline{\Alt^\circ(\theta)}$
denote the closure of $\Alt^\circ(\theta)$, consisting of all limits
in $\ThetaSet_0$ of sequences of strict alternatives.
Then $\overline{\Alt^\circ(\theta)}=\Alt(\theta)$ for  $\theta$.
\end{assumption}

Under this assumption, continuity of the KL divergence gives
$D^\circ(w,\theta)=D(w,\theta)$ for every allocation $w$.
The assumption holds for Gaussian arms with a common known variance and
means in a common interval of positive length. In this model, winner
probabilities follow the ordering of the means. A challenger tied for
first can become the unique winner by slightly raising its mean or,
if its mean is at the upper endpoint, slightly lowering the other tied means.
These changes can be arbitrarily small, so every weak alternative is a limit of strict alternatives.

Write $\kl(p,q)=p\log(p/q)+(1-p)\log((1-p)/(1-q))$ for the KL divergence between
Bernoulli distributions with success probabilities $p$ and $q$.
\begin{theorem}
\label{thm:lb}
For any $\delta\in(0,1/2)$, any strategy that is
$\delta$-PAC on $\ThetaSet_0^\star$, and any
$\theta\in\ThetaSet_0^\star$, \[
  \E_\theta[\tau_\delta]
  \geq T^\circ(\theta)\,\kl(1-\delta,\delta).
\]
Under Assumption~\ref{asm:alternative-closure}, $ T^\circ(\theta)=\Tstar(\theta).$
\end{theorem}
Fix a strict alternative $\theta'$. The probability of
recommending $a^\star(\theta)$ is at least $1-\delta$
under $\theta$. Under $\theta'$, the correct arm is
$a^\star(\theta')$, so recommending $a^\star(\theta)$
has probability at most $\delta$. The smallest binary KL
divergence consistent with these two probability bounds
is $\kl(1-\delta,\delta)$.
The information rate
$D^\circ(w,\theta)$ measures the evidence per observation
against the alternatives hardest to distinguish from
$\theta$. The best allocation gives a rate of
$1/T^\circ(\theta)$. Dividing the required evidence by
this rate gives the lower bound on expected sample size.
As $\delta\to0$, the required evidence satisfies
\[
  \kl(1-\delta,\delta)
    =(1-2\delta)\log\frac{1-\delta}{\delta}
    \sim\log(1/\delta).
\]
The lower bound therefore grows
as $T^\circ(\theta)\log(1/\delta)$. A larger
$T^\circ(\theta)$ means that even the best allocation
collects evidence more slowly at that instance.

\section{Track-and-Stop-P}
\label{sec:oracle}
\label{sec:algorithm}
The lower bound in Theorem~\ref{thm:lb} motivates maximizing
the information rate against alternatives with a different winner. Under
Assumption~\ref{asm:alternative-closure}, strict and weak alternatives
give the same rate, so the target allocation satisfies
\begin{equation}
  w^\star(\theta)\in\arg\max_{w\in\SigK}D(w,\theta).
  \label{eq:exact-allocation}
\end{equation}
Computing $w^\star(\theta)$ requires finding the least
favorable alternative in \eqref{eq:exact-information-rate} for each
candidate allocation. This search can involve every arm, and the set of
alternatives need not be convex. The sampling rule uses a local Fisher approximation to compute
target proportions from the current parameter estimates. To decide when to
stop, it uses a certified lower bound on the KL cost over the full
alternative set.

\subsection{Local Fisher approximation}
\label{sec:local-fisher}

We linearize the winner-probability gap at the current model to capture
the effect of arm-wise perturbations on the answer-changing constraint.
We approximate their KL cost by the quadratic form induced by Fisher
information. Together, these approximations yield the local Fisher
projection. By retaining all
arm-parameter directions, this construction preserves the local influence
of all arms.

Fix an instance $\theta$ with unique best arm $a=a^\star(\theta)$ and a
challenger $m\ne a$, and write
$\Delta_m=P_a(\theta)-P_m(\theta)>0$.
For each arm $k$, define
\[
    g_{k,m}
    :=\nabla_{\theta_k}(P_m-P_a)(\theta).
\]
This gradient describes how the difference $P_m-P_a$
changes with the parameters of arm $k$. Write
$I_k=I(\theta_k)$ for the Fisher information of arm $k$.

\begin{lemma}
\label{lem:lf-expansions}
Suppose the arms have independent rewards from the regular exponential
family in \eqref{eq:reward-density}, with natural parameters in the compact
set $\ThetaSet_{\mathrm c}$. For sufficiently small perturbations
$h=(h_1,\ldots,h_K)$, the following expansions hold.
\begin{align*}
 P_m(\theta+h)-P_a(\theta+h)
   &=-\Delta_m+\sum_{k=1}^K g_{k,m}^{\top}h_k+O(\|h\|^2),\\
 \mathrm{KL}(\nu_{\theta_k},\nu_{\theta_k+h_k})
   &=\tfrac12 h_k^\top I_k h_k+O(\|h_k\|^3),\qquad k\in[K].
\end{align*}
The remainder bounds are uniform over $\theta\in\ThetaSet_0^\star$
and $m\ne a$.
\end{lemma}

The search in \eqref{eq:exact-information-rate} can be
split by challenger. For $m$, we minimize the weighted
KL cost over $\Alt_m(\theta)$, so the alternative
$\lambda=\theta+h$ must satisfy $P_m(\lambda)\ge P_a(\lambda)$.
The first-order approximation to this constraint is
$\sum_k g_{k,m}^{\top}h_k\ge\Delta_m$.
We use the quadratic KL approximation to compare
perturbations that satisfy this constraint.
The local information projection for challenger $m$ is
\begin{equation}
    D_m^{\mathrm{LF}}(w,\theta)
    :=
    \inf_{\substack{
        h\in\mathbb R^{Kd}\\
        \sum_k g_{k,m}^{\top}h_k\ge\Delta_m
    }}
    \frac12\sum_{k=1}^K w_k h_k^\top I_k h_k.
    \label{eq:lf-projection}
\end{equation}
The objective is the approximate KL cost of $h$, with
each arm's contribution weighted by $w_k$. The constraint
requires the linearized increase in $P_m-P_a$ to be at
least the initial gap $\Delta_m$. With positive weights,
the cheapest perturbation reaches equality. Any
perturbation that puts $m$ ahead can be scaled down
until it just closes the gap, reducing the cost.
The local problem allows every $h$ that satisfies the
linearized constraint, including those for which
$\theta+h$ falls outside $\ThetaSet_0$. Relaxing the
domain constraint allows the closed-form solution below.

\begin{proposition}
\label{prop:h_solution}
Suppose that $w_k>0$ and $I_k\succ0$ for every $k$, and that
$g_{k,m}\ne0$ for at least one arm.
The  problem in \eqref{eq:lf-projection}
has a unique solution with components
\[
    h_{k,m}^{\mathrm{LF}}
    =
    \frac{\Delta_m}{C_m(w,\theta)}
    \frac{I_k^{-1}g_{k,m}}{w_k},
\]
where $C_m(w,\theta):=\sum_{k=1}^K q_{k,m}(\theta)/w_k$ and $ q_{k,m}(\theta)$
is the Fisher sensitivity score 
\begin{equation}
    q_{k,m}(\theta):=g_{k,m}^{\top}I_k^{-1}g_{k,m}.
    \label{eq:fisher-sensitivity}
\end{equation}
\end{proposition}

Substituting this solution into the objective in
\eqref{eq:lf-projection} gives the minimum cost
\[
    D_m^{\mathrm{LF}}(w,\theta)
    =
    \frac{\Delta_m^2}{2C_m(w,\theta)}.
\]
For fixed $C_m(w,\theta)$, the cost grows with the
square of the gap. For a given gap, the cost is lower
when the gap is sensitive to changes in parameters
that are hard to estimate under $w$. For example, if
an arm affects the gap and receives little sampling
weight, a change in its reward distribution can close
the linearized gap at a low weighted KL cost.
In the local approximation, this means that the data
provide little evidence per observation to tell
$\theta$ and the perturbed model apart.
The contribution of arm $k$
to closing the linearized gap is
$ g_{k,m}^{\top}h_{k,m}^{\mathrm{LF}}
    =
    (w_kC_m(w,\theta))^{-1}\Delta_m
    q_{k,m}.
$
Each arm's share of the gap is proportional to the numerator
$q_{k,m}/w_k$. An arm other than $a$ or $m$ can
have a positive share, so holding it fixed can raise
the minimum cost.

\begin{corollary}
\label{corollary:strict_increases}
Under the conditions of the preceding proposition, imposing $h_r=0$
for an arm $r\notin\{a,m\}$ cannot decrease the local projection cost.
The increase is strict if
\[
    q_{r,m}>0
    \qquad\text{and}\qquad
    \sum_{k\ne r}\frac{q_{k,m}}{w_k}>0.
\]
If all remaining arms have zero sensitivity, the restricted problem
is infeasible.
\end{corollary}

\begin{figure}[t]
\centering
    \includegraphics[width=0.8\textwidth]{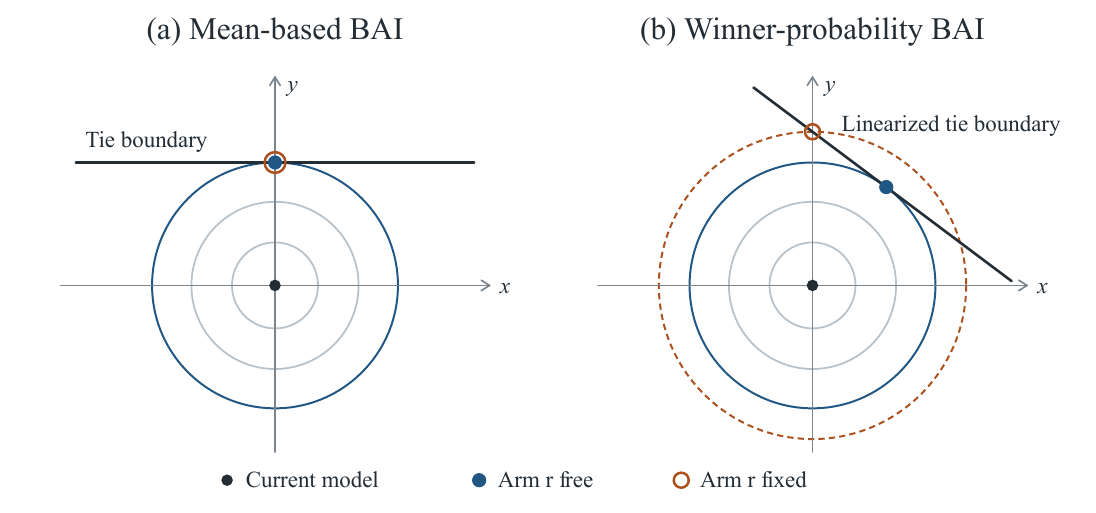}
    \caption{
Two-dimensional slices of the $Kd$-dimensional
perturbation space. The origin ($h=0$) represents
the current model $\theta$. The horizontal coordinate
$x$ changes only arm $r\notin\{a,m\}$, and the vertical
coordinate $y$ changes the other arms. Since these
directions change disjoint groups of arms, we can
scale the axes so that the quadratic KL cost is
$(x^2+y^2)/2$.
Moving along the $y$-axis holds arm $r$ fixed.
}
    \label{fig:lf-geometry}
\end{figure}

Figure~\ref{fig:lf-geometry} illustrates
Corollary~\ref{corollary:strict_increases}.
The figure's axes follow the
two parts of the local Fisher solution, with the
$x$-axis for arm $r$ and the $y$-axis for the other
arms. If the solution leaves arm $r$ unchanged, any
direction in that arm's parameters can serve as the
$x$-axis.
In the left panel, the mean gap depends only on arms
$a$ and $m$. The tie boundary is horizontal, so
holding arm $r$ fixed leaves the projection unchanged
\citep[Lemma~3]{garivier2016optimal}. For Gaussian arms with known
variances and unrestricted means, the mean constraint is linear and the
KL cost is quadratic, so the local Fisher projection is exact
\citep[Section~2.2]{jourdan2023unknownvariances}.
In the right panel, changing arm $r$ affects the winner-probability gap.
The blue dot marks the point on the linearized tie boundary closest to
the origin when arm $r$ is free to vary. Holding arm $r$ fixed restricts
the projection to the $y$-axis. The orange circle marks this
restricted solution, which lies on a contour with a higher quadratic
KL cost.

For fixed $w$, the KL minimization in
\eqref{eq:exact-information-rate} takes the smallest
cost over all challengers. Replacing each challenger's
exact cost by $D_m^{\mathrm{LF}}(w,\theta)$ gives the
local Fisher rate and its maximizing allocation
\begin{equation}
    D^{\mathrm{LF}}(w,\theta)
    :=
    \min_{m\ne a}D_m^{\mathrm{LF}}(w,\theta),
    \qquad
    w^{\mathrm{LF}}(\theta)
    \in
    \arg\max_{w\in\SigK}D^{\mathrm{LF}}(w,\theta).
    \label{eq:lf-allocation}
\end{equation}
The allocation $w^{\mathrm{LF}}(\theta)$ approximates
the target in \eqref{eq:exact-allocation}.
For fixed $\theta$, the local Fisher rate is an infimum of linear
functions of $w$ by \eqref{eq:lf-projection}. When finite, it is concave
and upper semicontinuous, so it attains its maximum on the compact simplex.
The closed-form inner projection eliminates repeated searches over the
full alternative set when evaluating this surrogate, providing a
tractable objective for allocation optimization.
We next describe the sampling rule and the stopping rule used in
Algorithm~\ref{alg:main}.

\subsection{Sampling rule}
\label{sec:sampling-rule}

We collect $n_0$ observations from each arm to estimate its
distribution.
Adaptive sampling begins after $t_0=Kn_0$ rounds.
At the start of each later round $t$, we compute the parameter estimate
$\hat\theta(t)$ from $\mathcal F_{t-1}$, the information available before round $t$, and choose the current recommendation
$\ha_t$ by maximizing the winner probability at $\hat\theta(t)$, breaking
ties by the smallest arm index. If the maximum is tied, we set
$w^{\mathrm{LF}}(\hat\theta(t))=\widetilde w(t)=\mathbf 1/K$. A tied
challenger has zero gap, so $h=0$ gives zero cost in
\eqref{eq:lf-projection} for every allocation. If the estimates converge
to an instance with a unique winner, continuity of the winner
probabilities implies that ties occur only finitely often.
Denote the set of rounds at which we check for stopping by
\[
\mathcal T\subseteq\{t_0+1,t_0+2,\ldots\}.
\]
If sampling continues and the estimated winner is unique, we compute
each challenger's gap from the estimated winner and the Fisher sensitivity
scores $q_{k,m}(\hat\theta(t))$ in \eqref{eq:fisher-sensitivity}. For
challenger $m$, a larger score means that a small change in arm $k$ can
have a larger first-order effect on the gap for the same KL cost. We use a deterministic numerical solver
to maximize $D^{\mathrm{LF}}(w,\hat\theta(t))$ over $w\in\SigK$, as in
\eqref{eq:lf-allocation}. If  the solver
returns an allocation in $\SigK$ that passes its accuracy check, we use
that allocation as $\widetilde w(t)$. Otherwise, we set
$\widetilde w(t)=\mathbf 1/K$.

We turn the target proportions into arm selections using cumulative
tracking (C-Tracking) \citep[Section~3.1]{garivier2016optimal}.
Let $\Pi$ denote Euclidean projection. With the exploration floor
$\varepsilon_t:=1/(2\sqrt{K^2+t})$, we set
\begin{equation}
    p(t):=\Pi_{\{w\in\SigK:\,\min_k w_k\ge\varepsilon_t\}}
    \bigl(\widetilde w(t)\bigr),
    \label{eq:tracking-target}
\end{equation}
The $k$th component $p_k(t)$ of $p(t)$ is the target sampling share
for arm $k$ in round $t$. In the last subsection, we show how a nonleading
arm can affect the winner comparison, as shown in the right panel of Figure~\ref{fig:lf-geometry}.
Early estimates can understate
this effect, so the exploration floor keeps every arm sampled as the
estimates improve.
\begin{algorithm}[t]
\caption{\algname}
\label{alg:main}
\normalsize
\begin{algbody}
\item Sample arms $1,\ldots,K$ in order for $n_0$ cycles, for a total of
$t_0=Kn_0$ rounds. 

\item Compute the  estimate $\htheta(t)\in\ThetaSet_0$
from $\calF_{t-1}$ and choose the recommendation
\[
  \ha_t=\min\arg\max_{k\in[K]}\Pwin_k(\htheta(t)).
\]

\item At $t\in\mathcal T$, stop if a certified
lower bound $\underline{\Lambda}(t)$ on $\Lambda(t)$ in
\eqref{eq:full-glr-statistic} satisfies
\[
  \underline{\Lambda}(t)\ge c_\delta(t),
\]
for a calibrated threshold  $c_\delta(t)$  such as
\eqref{eq:calibrated-threshold}. If the threshold is reached, set
$\tau_\delta=t-1$ and return $\widehat a_{\mathrm{out}}=\ha_t$.

\item If the estimated maximum is tied, set $\widetilde w(t)=\mathbf 1/K$.
Otherwise solve \eqref{eq:lf-allocation} for $\widetilde w(t)$, using
$\mathbf 1/K$ if the solver fails its accuracy check.

\item Project $\widetilde w(t)$ using \eqref{eq:tracking-target}
and choose $A_t$ by \eqref{eq:c-tracking-choice}.
Observe $Y_{A_t,t}$, update the counts, and repeat
from Step~2 at round $t+1$.
\end{algbody}
\end{algorithm}

During initialization, we pull each arm in order and
repeat this cycle $n_0$ times. After initialization,
C-Tracking compares the target number of additional pulls through
round $t$, $\sum_{s=t_0+1}^t p_k(s)$, with the number already made
before round $t$, $N_k(t)-n_0$. It selects an arm with the largest
shortfall,
\begin{equation}
    A_t\in\arg\max_{k\in[K]}
    \left\{\sum_{s=t_0+1}^{t}p_k(s)-\bigl(N_k(t)-n_0\bigr)\right\},
    \qquad t>t_0.
    \label{eq:c-tracking-choice}
\end{equation}
Pulling an arm with shortfall $x$ reduces that shortfall by one and
changes the sum of squared shortfalls by $(x-1)^2-x^2=1-2x$.
Pulling the arm with the largest shortfall minimizes the gap to the cumulative targets after this round.

For the convergence claim below, we make two assumptions. First, $\hat\theta(t)$ converges almost surely to
$\theta$ whenever every arm is sampled infinitely often.
This holds if each arm's estimate is a measurable global
maximizer of its likelihood over $\ThetaSet_{\mathrm{c}}$ (Appendix~\ref{app:threshold-growth}).
Second, with
probability one under $\mathbb P_\theta$, the numerical error
is sublinear,
\begin{equation}\label{equ:condition}
    \sum_{s=t_0+1}^{t}
    \left\|
        \widetilde w(s)
        -w^{\mathrm{LF}}\bigl(\hat\theta(s)\bigr)
    \right\|
    =o(t).
\end{equation}

\begin{proposition}
\label{prop:allocation-convergence}
After initialization, run C-Tracking \eqref{eq:c-tracking-choice}
indefinitely with the projected targets \eqref{eq:tracking-target}.
For every arm $k$ and every round $t>t_0$,
\begin{equation}
    \left|
        N_k(t)-n_0-\sum_{s=t_0+1}^{t-1}p_k(s)
    \right|
    \le K-1,
    \qquad
    N_k(t)\ge\sqrt{t}-c_{K,n_0},
    \label{eq:exploration-bound}
\end{equation}
where $c_{K,n_0}$ is a finite constant depending only on $K$ and $n_0$.
Under the estimator consistency assumption, the numerical error condition
\eqref{equ:condition}, and continuity of the selected allocation
$w^{\mathrm{LF}}$ at $\theta$, we have with probability one under
$\mathbb P_\theta$
\begin{equation}
    \frac{N_k(t)}{t-1}
    \longrightarrow w_k^{\mathrm{LF}}(\theta)
    \qquad \text{for every } k\in[K].
    \label{eq:allocation-convergence}
\end{equation}
\end{proposition}

The second inequality in \eqref{eq:exploration-bound}
guarantees infinitely many observations from each arm, so the
consistency assumption applies. Equation \eqref{eq:allocation-convergence} shows that the sampling
proportions converge to the allocation $w^{\mathrm{LF}}(\theta)$ from \eqref{eq:lf-allocation}.

\subsection{Stopping rule}
\label{sec:stopping-rule}

At the start of round $t$, after $t-1$ observations, denote the 
current arm recommendation by  $\ha_t$.
For each challenger $m\ne\ha_t$, we evaluate the KL projection at
the parameter estimate $\hat\theta(t)$ with sample counts $N_k(t)$ as weights.
This gives
\[
    \Lambda_m(t)
    :=
    \inf_{\substack{
        \theta'\in\ThetaSet_0\\
        \Pwin_m(\theta')\ge\Pwin_{\ha_t}(\theta')
    }}
    \sum_{k=1}^K N_k(t)\,
    \mathrm{KL}\bigl(\nu_{\htheta_k(t)},\nu_{\theta_k'}\bigr).
\]
We denote the smallest cumulative
information cost required for some challenger to match or exceed
the current recommendation by
\begin{equation}
    \Lambda(t):=\min_{m\ne\ha_t}\Lambda_m(t).
    \label{eq:full-glr-statistic}
\end{equation}
When $\hat\theta(t)$ has a unique winner,
$\Lambda(t)=(t-1)D(N(t)/(t-1),\hat\theta(t))$, where $D$ is the information
rate defined in \eqref{eq:exact-information-rate}.
A sufficiently large value of $\Lambda(t)$ provides evidence against
every model in which a challenger ties or beats $\ha_t$ in winner
probability.
For the winner-probability objective, the constraint
$\Pwin_m(\theta')\ge\Pwin_{\ha_t}(\theta')$ can involve all arm
parameters. Linearizing the constraint can
exclude alternatives with low KL cost, and the Fisher quadratic can
overestimate the divergence. Evaluating the exact objective at a
feasible alternative gives an upper bound on the minimum for that
challenger. 

We base the stopping decision on a certified lower bound
$\underline{\Lambda}(t)\le \Lambda(t).$
For each challenger, we cover the joint parameter space $\ThetaSet_0$ with boxes
and discard a box only when the challenger cannot tie or beat $\ha_t$
anywhere in it. The remaining boxes contain every feasible alternative,
so a lower bound on the KL cost over these boxes is valid for that
challenger. We take the smallest bound across challengers and continue
sampling if the search cannot certify a stop.
Appendices~\ref{app:compute-certificate} and~\ref{app:mesh-cost} give
the bounds and the cost of refining the boxes.

At times $t\in\mathcal T$, the algorithm checks whether
$\underline{\Lambda}(t)$ has reached the stopping threshold $c_\delta(t)$ described below.
If the current recommendation $\ha_t$ is incorrect, the true parameter
$\theta$ is feasible for the challenger $a^\star(\theta)$. The minimum
$\Lambda(t)$ is then at most the cumulative KL cost at $\theta$. An incorrect
stop therefore implies
\[
    c_\delta(t)
    \le \underline{\Lambda}(t)
    \le \Lambda(t)
    \le
    \sum_{k=1}^K N_k(t)\,
    \mathrm{KL}\bigl(\nu_{\htheta_k(t)},\nu_{\theta_k}\bigr).
\]
We call a stopping threshold $c_\delta(t)$ calibrated for the
distribution family if for every $\theta\in\ThetaSet_0^\star$ and
every predictable sampling rule,
\[
    \mathbb P_\theta\!\left(
        \exists t\ge1:
        \sum_{k=1}^K N_k(t)\,
        \mathrm{KL}\bigl(\nu_{\htheta_k(t)},\nu_{\theta_k}\bigr)
        \ge c_\delta(t)
    \right)
    \le\delta.
\]
Anytime KL bounds of this form are used for sequential identification in
one-parameter exponential families
\citep[Theorem~7 and Proposition~15]{Kaufmann2021}.
One calibrated choice of $c_\delta(t)$ is given below.
Appendix~\ref{app:erroneous-stopping-proof} proves its validity by applying
Ville's inequality to a mixture of likelihood ratios.
\begin{equation}
  c_{\mathrm{half},\delta}(t)
  =\log\frac{1}{\delta}
   +\sum_{k=1}^K\left[
      \frac d2\log(N_k(t)+1)-\log c_\rho+\overline B_k(t)
    \right].
  \label{eq:calibrated-threshold}
\end{equation}
Here $d$ is the dimension of each arm parameter, $N_k(t)$
is the number of observations from arm $k$ before round $t$, and $c_\rho>0$
is a calibration constant for the reward family. It depends on the chosen
radius $\rho>0$ and the set of arm parameters used in the likelihood mixture. The term
$\overline B_k(t)$ bounds the likelihood correction for arm $k$ at
its current estimate $\htheta_k(t)$. It accounts for a possibly nonzero
gradient of the log likelihood at this estimate. We set $\overline B_k(t)=0$
whenever $N_k(t)=0$. Appendix~\ref{app:threshold-growth}
gives formulas for $c_\rho$ and $\overline B_k(t)$.
We use the same parameter estimate $\htheta(t)$ for the recommendation,
the KL projection, and threshold calibration.

\begin{proposition}
\label{prop:erroneous-stopping}
With the threshold in \eqref{eq:calibrated-threshold}, the stopping rule
in Algorithm~\ref{alg:main} satisfies
\[
    \mathbb P_\theta\!\left(
        \tau_\delta<\infty,\ 
        \widehat a_{\mathrm{out}}\ne a^\star(\theta)
    \right)
    \le\delta,
\]
for every $\theta\in\ThetaSet_0^\star$, $\delta\in(0,1)$, and predictable
sampling rule.
\end{proposition}

\section{Correctness and sample complexity}

\subsection{Almost-sure termination}

Proposition~\ref{prop:erroneous-stopping} bounds the probability that the
algorithm stops and returns an incorrect arm. The $\delta$-PAC guarantee
in \eqref{eq:delta-pac-general} also requires
$\mathbb P_\theta(\tau_\delta<\infty)=1$.

Fix $\theta\in\ThetaSet_0^\star$. For the limits in this section,
consider a run that continues sampling and computing the stopping
statistic after the stopping condition is met.
Assume that the exact information rate at the LF allocation satisfies
\begin{equation}
D\bigl(w^{\mathrm{LF}}(\theta),\theta\bigr)>0.
\label{eq:positive-lf-rate}
\end{equation}
By continuity, the weighted KL cost in
\eqref{eq:exact-information-rate} attains its minimum on the compact weak
alternative set. Condition~\eqref{eq:positive-lf-rate} therefore holds
exactly when every weak alternative changes the distribution of at least
one arm with positive LF weight. Positive weights for all arms suffice.
Under the assumptions of Section~\ref{sec:formulation},
the arms are independent and follow a common continuous regular exponential
family with positive definite Fisher information on the compact parameter
set $\ThetaSet_{\mathrm c}$.

\begin{proposition}
\label{prop:positive-information-rate}
Let $\suf(y)$ be the sufficient statistic in the reward distribution in 
\eqref{eq:reward-density}. If $v^\top\suf(y)$ is nondecreasing for some $v\ne0$, then at every instance $\theta\in\ThetaSet_0^\star$ with a
unique winner, every maximizer $w$ in \eqref{eq:lf-allocation} satisfies
\[
  \min_{k\in[K]} w_k>0
  \qquad\text{and}\qquad D(w,\theta)>0.
\]
\end{proposition}
To first order, moving one arm's natural parameter in
direction $v$ increases its winner probability and weakly decreases
each rival's. If an arm receives zero weight, changing only that arm
can therefore close a linearized gap at zero cost in \eqref{eq:lf-projection}.
An allocation with positive weights has positive LF rate.
Appendix~\ref{app:positive-information-rate} gives the proof.
Proposition~\ref{prop:positive-information-rate} verifies
\eqref{eq:positive-lf-rate} for Gaussian, gamma, and inverse Gaussian arms
with $v^\top\suf(y)=y$, and for lognormal and beta arms with $v^\top\suf(y)=\log y$.
For Weibull arms with a common known shape $p>0$ and unknown scales,
take $v^\top\suf(y)=y^p$.

For each fixed $\delta\in(0,1)$,
assume that with probability one under $\mathbb P_\theta$,
\begin{equation}
\frac{\Lambda(t)-\underline{\Lambda}(t)}{t}\longrightarrow 0,
\qquad c_\delta(t)=o(t)
\label{eq:termination-conditions}
\end{equation}
\begin{proposition}
\label{prop:exact-statistic-limit}
Suppose that $\htheta(t)\to\theta$ and the sampling
proportions satisfy \eqref{eq:allocation-convergence}, both with
probability one under $\mathbb P_\theta$. Then, with probability one
under $\mathbb P_\theta$,
\begin{equation}
\frac{\Lambda(t)}{t}\longrightarrow D\bigl(w^{\mathrm{LF}}(\theta),\theta\bigr).
\label{eq:exact-statistic-limit}
\end{equation}
\end{proposition}

\begin{theorem}
\label{thm:pac}
Fix $\theta\in\ThetaSet_0^\star$ and $\delta\in(0,1)$. Assume
\eqref{eq:positive-lf-rate}, \eqref{eq:termination-conditions}, and
\eqref{eq:exact-statistic-limit}. If $c_\delta(t)$ is calibrated and
$\mathcal T=\{t_0+1,t_0+2,\ldots\}$, Algorithm~\ref{alg:main} satisfies
\eqref{eq:delta-pac-general} at $\theta$.
\end{theorem}

The first limit in \eqref{eq:termination-conditions} gives the
certified statistic the same limiting rate as the exact statistic in
\eqref{eq:exact-statistic-limit}. If this rate is positive, the
certified statistic eventually exceeds the sublinear threshold.
Appendix~\ref{app:mesh-cost} gives a box refinement rule
that ensures the first limit in \eqref{eq:termination-conditions}.
Appendices~\ref{app:threshold-growth} and~\ref{app:experimental-threshold-growth}
give conditions for sublinear threshold growth. For error control in the
experiments, it suffices to certify at stopping that every alternative
has KL cost at least $c_\delta(t)$
(Appendix~\ref{app:winner-probability-certification}).

\subsection{Sample complexity}
\label{sec:sample-complexity}

For all $\delta$, use the same run continued beyond stopping,
with a sampling rule and certified lower bound.
Write $D_{\mathrm{alg}}=D(w^{\mathrm{LF}}(\theta),\theta)>0$ for the exact
information rate at the local Fisher allocation and let $L_\delta=\log(1/\delta)$.
For each fixed $c>1/D_{\mathrm{alg}}$, consider round $t_{\delta,c}=\lceil cL_\delta\rceil+1$,
after $\lceil cL_\delta\rceil$ observations. We require that
\begin{equation}
  \limsup_{\delta\to0}
  \frac{c_\delta(t_{\delta,c})}{L_\delta}\leq1
  \qquad\text{almost surely}.
  \label{eq:threshold-at-log-rounds}
\end{equation}

\begin{theorem}
\label{thm:asconvergence}
Suppose Algorithm~\ref{alg:main} checks for stopping at every
adaptive round. Assume \eqref{eq:positive-lf-rate} and, almost surely on
the common continuation, \eqref{eq:exact-statistic-limit}, the first limit
in \eqref{eq:termination-conditions}, and \eqref{eq:threshold-at-log-rounds}.
Then, with probability one under $\mathbb P_\theta$,
\[
\limsup_{\delta\rightarrow0}
\frac{\tau_\delta}{\log(1/\delta)}
\le
\frac{1}{D\bigl(w^{\mathrm{LF}}(\theta),\theta\bigr)}.
\]
\end{theorem}

At $t=t_{\delta,c}$, an additive term of order $\log(1+t)$
is $O(\log L_\delta)=o(L_\delta)$. Appendix~\ref{app:threshold-growth}
gives conditions under which the calibrated threshold in
\eqref{eq:calibrated-threshold} is at most $L_\delta+O(\log(1+t))$
at these rounds and hence satisfies \eqref{eq:threshold-at-log-rounds}.

The \emph{allocation efficiency} is the fraction of the
optimal information rate $D^\star(\theta)=\sup_{w\in\SigK}D(w,\theta)$
attained by the local Fisher allocation,
\[
\gamma_{\mathrm{LF}}(\theta)
:=
\frac{D\bigl(w^{\mathrm{LF}}(\theta),\theta\bigr)}
     {D^\star(\theta)}
\in(0,1].
\]
Under Assumption~\ref{asm:alternative-closure}, the leading
constant in the lower bound on expected sample size in Theorem~\ref{thm:lb}
is $T^\star(\theta)=1/D^\star(\theta)$. The leading constant in the
almost-sure upper bound of Theorem~\ref{thm:asconvergence} is
$1/D_{\mathrm{alg}}=T^\star(\theta)/\gamma_{\mathrm{LF}}(\theta)$. Thus the upper
and lower bounds have similar leading constants when the allocation
efficiency is close to one.

\subsection{Gaussian arms near a tie}
Consider $K\geq2$ Gaussian arms with unknown means and variances.
Fix distinct arms $a,b\in[K]$ and let $n$ index a sequence of instances with
$\theta^{(n)}\to\theta^0\in\operatorname{int}(\ThetaSet_0)$.
Arm $a$ is the unique winner at each $\theta^{(n)}$. At $\theta^0$, arms
$a$ and $b$ are the only arms tied for first place and have different
variances. Write $\Delta_n=P_a(\theta^{(n)})-P_b(\theta^{(n)})$ for the
gap between these fixed arms at $\theta^{(n)}$.

The gap \(\Delta_n\) tends to zero while the other gaps from first place stay positive. A small parameter change can reverse the ranking of \(a\) and \(b\), which motivates a local approximation to the KL projection. Because the two leaders have different variances, changing the mean of an arm below first place can affect \(P_a-P_b\). Let $q_k^{(n)}=q_{k,b}(\theta^{(n)})$ be the sensitivity score in
\eqref{eq:fisher-sensitivity} for arm $k$ in the comparison of $a$ and $b$.

\begin{theorem}
\label{thm:gaussian-near-tie}
For all sufficiently large $n$, the allocation that maximizes the local
Fisher rate $D^{\mathrm{LF}}(w,\theta^{(n)})$ over $w\in\SigK$ as in
\eqref{eq:lf-allocation} satisfies
\[
  w_k^{\mathrm{LF}}(\theta^{(n)})
    =\frac{\sqrt{q_k^{(n)}}}{\sum_{j=1}^K\sqrt{q_j^{(n)}}},
  \qquad
  1-\gamma_{\mathrm{LF}}(\theta^{(n)})=O(\Delta_n).
\]
\end{theorem}
At $\theta^0$, every arm's mean affects the gap between
$a$ and $b$ to first order, so each sensitivity score $q_k^{(n)}$ has a
positive limit. Maximizing the local Fisher rate for this comparison
gives $w_k^{\mathrm{LF}}(\theta^{(n)})\propto\sqrt{q_k^{(n)}}$. Thus even
arms far from first place receive a positive limiting share of observations.

\begin{proposition}
\label{prop:gaussian-arm-bound}
Under the conditions of Theorem~\ref{thm:gaussian-near-tie}, there is a
constant $C$ such that, for all sufficiently large $n$, any
$\delta$-PAC strategy with $\delta\in(0,1/2)$ satisfies
\[
  \mathbb E_{\theta^{(n)}}[N_k(\tau_\delta+1)]
  \ge \frac{2q_k^{(n)}}{\Delta_n^2(1+C\Delta_n)}
       \kl(1-\delta,\delta),
  \qquad k\in[K].
\]
\end{proposition}
An arm far from first place still matters for identifying the
winner, since a change in its distribution can reverse the ranking of
$a$ and $b$. Every $\delta$-PAC strategy 
needs at least on the order of $\Delta_n^{-2}$ observations in
expectation from each arm.

\section{Simulations}
\label{sec:numerical-results}

We compare our algorithm \algname{} (TaS-P) with baseline BAI methods
for identifying the arm with the highest winner probability.\footnote{Code  to reproduce the experiments  is available at \url{https://github.com/lilacyll/winner-probability-bai}.} All
experiments use $K=5$ arms, $n_0=10$ initial observations per arm, and
100 independent runs.

\begin{figure}[t]
\vspace{15pt}
    \centering
    \includegraphics[width=0.99\textwidth]
        {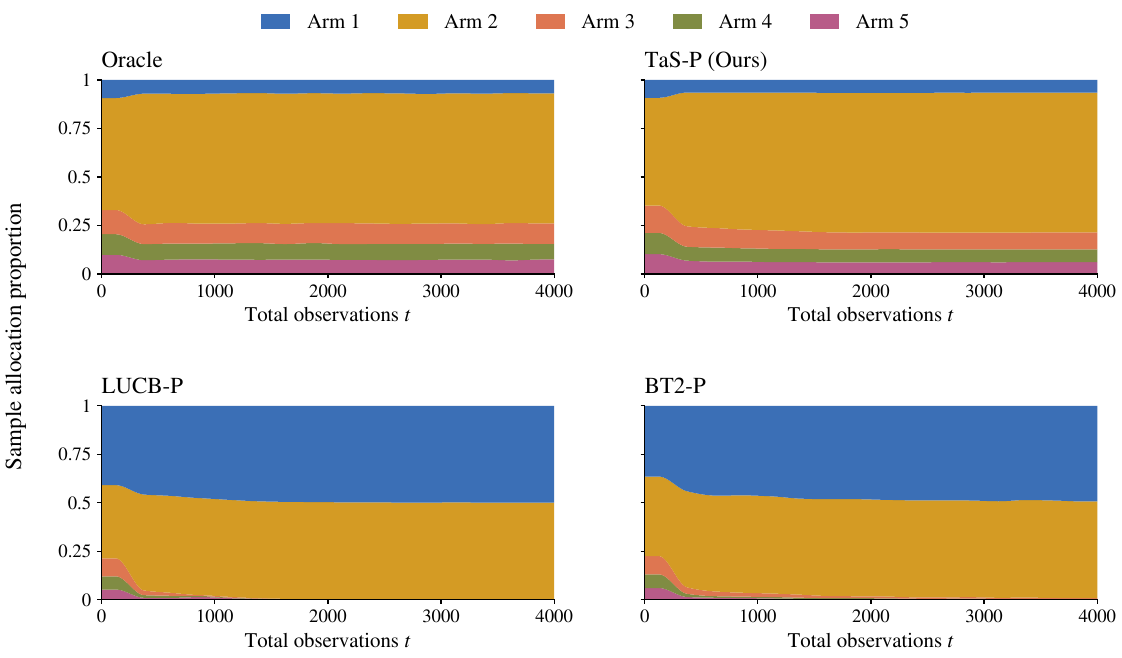}
        \vspace{15pt}
    \caption{
        Sampling allocations in the Gaussian example.
        Each colored band shows the arm proportion from
        one arm in successive windows of 250 observations, averaged
        over 100 independent runs. LUCB-P and BT2-P increasingly
        concentrate on arms~1 and~2. Oracle and TaS-P continue to
        allocate substantial shares to arms~3--5.
    }
    \label{fig:sampling-proportions}
\end{figure}

\begin{figure}[h]
\vspace{5pt}
    \centering
    \includegraphics[width=0.6\linewidth]{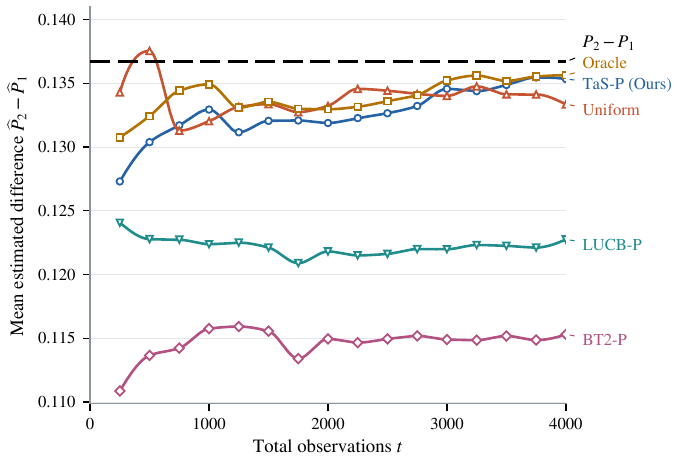}
    \vspace{5pt}
    \caption{
        Mean estimated winner-probability gap $\widehat P_2-\widehat P_1$
        over 100 independent runs in the Gaussian example of
        Figure~\ref{fig:sampling-proportions}. The dashed line marks the
        true gap $P_2-P_1$.
    }
    \label{fig:winner-gap-estimates}
\end{figure}

LUCB-P adapts the lower and upper confidence bounds (LUCB) method of
\citet{kalyanakrishnan2012pac} to winner probabilities. It selects the
arm with the highest estimated winner probability and the remaining arm
with the highest upper confidence bound on its winner probability.
BT2-P is a winner-probability version of Bayesian top-two sampling
(BT2), inspired by the top-two approach of \citet{russo2020simple}. It ranks arms by
winner probability under one joint posterior draw and samples one of
the top two with equal probability. Classical Track-and-Stop (TaS)
tracks an allocation that maximizes the estimated information rate
for identifying the arm with the largest mean. TaS-P tracks the 
local Fisher allocation computed from the current parameter estimates and
uses a certified lower bound on the full KL statistic to decide when
to stop. Oracle numerically approximates the allocation in
\eqref{eq:exact-allocation} at the true arm parameters. Uniform samples all arms equally.

\subsection{Sampling proportions and gap estimation}

We use the five Gaussian arms from the opening example in the
introduction. Their mean vector is
$(0.50,\,0.40,\,-0.10,\,-0.40,\,-0.70)$ and their variance vector is
$(0.01,\,2.25,\,1.00,\,1.21,\,2.25)$.
Arm~1 has the largest mean, and arm~2 has the largest winner
probability.

We disable stopping to compare the sampling rules at the same sample
sizes. Figure~\ref{fig:sampling-proportions} shows the share of samples
drawn from each arm in successive windows of 250
observations. LUCB-P and BT2-P increasingly concentrate on arms~1 and~2
and draw few samples from arms~3--5. This can make it harder to
identify the winner. Figure~\ref{fig:coupling} illustrates how changing
the variance of just one of these arms can reverse the ranking of arms~1 and~2.
Both \algname{} and Oracle continue
to sample arms~3--5. In the final window, the sampling share of each of
these arms under \algname{} is several times the exploration floor,
which sets a minimum target share below $1\%$ per arm.

Figure~\ref{fig:winner-gap-estimates} shows the estimated
winner-probability gap $\widehat P_2-\widehat P_1$, averaged
over 100 runs. The estimates under \algname{} and Oracle move toward
the true gap $P_2-P_1$. LUCB-P and BT2-P underestimate the gap
throughout, with larger absolute bias than Uniform.
The reward distributions of arms~3--5 also affect the gap, so sampling
these arms helps resolve the comparison between arms~1 and~2.

\vspace{5pt}

\subsection{Stopping times for lognormal rewards}
\label{sec:stopping-unknown-variances}

We next compare stopping times for \algname{}, Uniform, and Oracle
using the same stopping rule. We use error tolerances
$\delta\in\{10^{-1},10^{-2},10^{-3},10^{-4},10^{-5}\}$ and count the
initial observations in the stopping times.
The synthetic experiment uses the same five Gaussian arms as
the preceding sampling-proportions experiment.

\begin{figure}[t]
\vspace{10pt}
    \centering
    \includegraphics[width=0.49\linewidth]{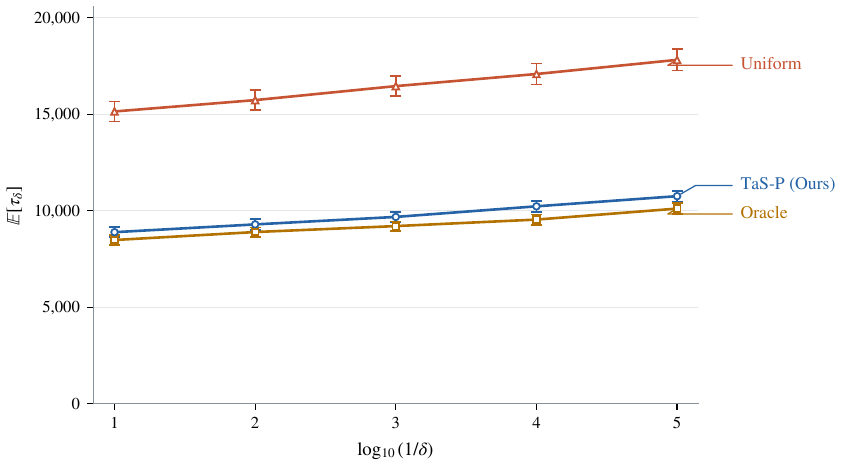}%
    \hfill
    \includegraphics[width=0.49\linewidth]{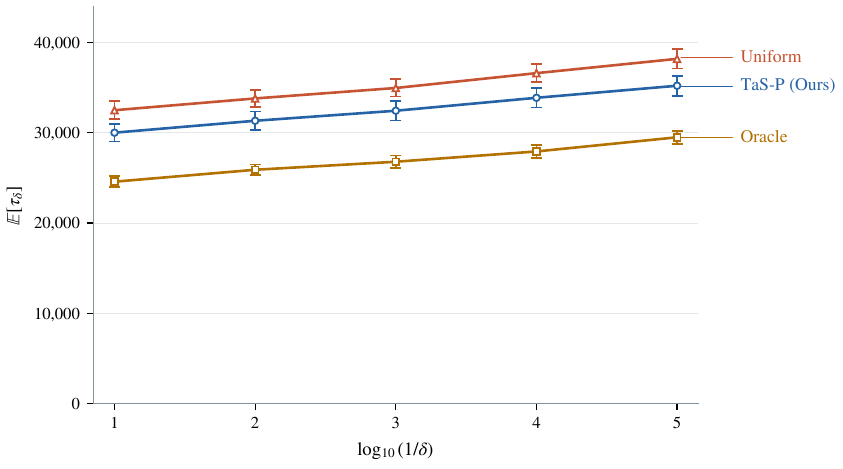}
    \vspace{10pt}
    \caption{Mean stopping times in the synthetic Gaussian example
    (left) and the lognormal example based on historical call-center
    records (right). The means are taken over 100 independent runs.
    Error bars show $\overline\tau\pm1.96s_\tau/\sqrt{100}$, where
    $s_\tau$ is the sample standard deviation of the stopping times.}
    \label{fig:lognormal-stopping}
\end{figure}

The left panel of Figure~\ref{fig:lognormal-stopping} reports the mean
stopping times of \algname{}, Uniform, and Oracle. Across all
tested error tolerances, \algname{} uses substantially fewer
observations on average than Uniform and remains close to Oracle.
Thus, in this Gaussian example, adaptive allocation based on
local information from all arms reduces
the number of observations required for identification.
We next consider a semisynthetic example based on service durations
from the Technion
``Anonymous Bank'' call-center records.\footnote{The data and documentation are available at
\url{https://serveng.technion.ac.il/homeworks/call-center-data/}.}
We generate service durations $D_k=\exp(-X_k)$ from fitted Gaussian
distributions for $X_k$. The arm with the highest winner probability
for $X_k$ is most likely to have the shortest service duration.
The right panel of Figure~\ref{fig:lognormal-stopping} shows that
\algname{} again uses fewer observations on average than Uniform,
with a larger gap to Oracle than in the synthetic example.

\begin{figure}[t]
\vspace{10pt}
    \centering
    \includegraphics[width=0.7\linewidth]{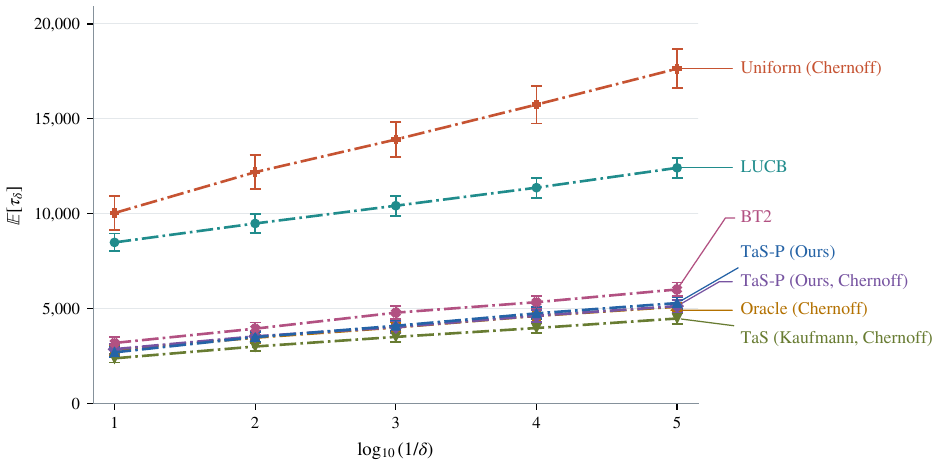}
    \caption{Mean stopping times in the second Gaussian example with known
    variances, where the same arm has the highest mean and winner
    probability.}
    \label{fig:aligned-gaussian-stopping}
\end{figure}

\subsection{Comparison when objectives align}
\label{sec:stopping-aligned-objectives}

Finally, we consider Gaussian arms with mean vector
$(0.50,\,0.40,\,-0.10,\,-0.40,\,-0.70)$ and standard-deviation vector
$(0.20,\,0.80,\,0.20,\,0.20,\,0.20)$. The variances are known. Arm~1 has
both the largest mean and the highest winner probability.
Figure~\ref{fig:aligned-gaussian-stopping} shows that \algname{}
uses substantially fewer observations on average than Uniform
(Chernoff), BT2, and LUCB, while remaining competitive with the
mean-based Track-and-Stop algorithm \citep{garivier2016optimal}.

TaS-P (Chernoff) and Oracle (Chernoff) use the same
Chernoff-type stopping rule and have very similar mean stopping times.
In this example, computing the LF allocation from current parameter
estimates incurs little additional sampling cost relative
to the allocation computed at the true parameters. \algname{} and
TaS-P (Chernoff) share the same sampling rule and also have similar
stopping times, indicating a limited additional sampling cost for
the certified stopping mechanism.

\section{Conclusion}
\label{sec:conclusion}

We studied fixed-confidence identification of the arm most likely to
produce the largest reward. Changing the distribution of an arm with a
small chance of winning can reverse the ranking of the leading arms. The proposed method
\algname{} uses a local Fisher approximation to allocate observations
and a certified lower bound on the KL projection over the full
alternative set to decide when to stop. Calibration controls
the probability of an incorrect stop. Under the conditions of
Theorems~\ref{thm:pac} and~\ref{thm:asconvergence}, the algorithm
is $\delta$-PAC and its stopping time has an almost-sure asymptotic
upper bound proportional to $\log(1/\delta)$. When two
Gaussian arms with different variances approach a tie for first place,
we obtain the local Fisher allocation in closed form and show that the
ratio of its information rate to the optimal rate tends to one.
In the simulations, \algname{} estimates the winner-probability gap
more accurately than LUCB-P and BT2-P, stops earlier on average than
Uniform in a Gaussian example and a lognormal example, and remains competitive with
mean-based Track-and-Stop when both objectives select the same arm.

\bibliographystyle{plainnat}
\bibliography{main}
\appendix
\hypersetup{linkcolor=blue}
\newpage

\section{Proofs}
\label{app:proofs}

\subsection{Proof of Theorem~\ref{thm:lb}}
\label{app:lb}

\begin{proof}
Fix $\theta\in\ThetaSet_0^\star$ and a strict alternative
$\theta'\in\Alt^\circ(\theta)$. Such an alternative exists by exchanging
the winner's parameter with that of another arm. Write $\tau=\tau_\delta$
and $d_k=\KL(\nu_{\theta_k},\nu_{\theta_k'})$. Fix a deterministic horizon
$n$ and consider the history through $\tau\wedge n=\min\{\tau,n\}$.
The rule uses the same randomization and chooses each arm from the past
under both instances. The likelihood ratio of this history is therefore
\[
  L_{\tau\wedge n}=\prod_{t=1}^{\tau\wedge n}R_t,
  \qquad
  R_t=\frac{f(Y_{A_t,t};\theta_{A_t})}{f(Y_{A_t,t};\theta'_{A_t})}.
\]
The log ratio $\log R_t$ is affine in
the sufficient statistic and has finite absolute mean by regularity of
the family in \eqref{eq:reward-density}. Given $\calF_{t-1}$, the arm
$A_t$ is known and its reward has density $f(\cdot;\theta_{A_t})$. Thus
\[
  \E_\theta[\log R_t\mid\calF_{t-1}]
  =\int_{\mathcal Y} f(y;\theta_{A_t})
      \log\frac{f(y;\theta_{A_t})}{f(y;\theta'_{A_t})}\,d\mu(y)
  =d_{A_t}.
\]
For $t\le n$, round $t$ is observed if $\tau\ge t$. Since this event
belongs to $\calF_{t-1}$, summing over rounds gives
\begin{align*}
  \E_\theta[\log L_{\tau\wedge n}]
  &=\sum_{t=1}^n\E_\theta[\1\{\tau\ge t\}\log R_t]
    =\sum_{t=1}^n\E_\theta[\1\{\tau\ge t\}d_{A_t}]\\
  &=\sum_{k=1}^K \E_\theta[N_k((\tau\wedge n)+1)]\,d_k .
\end{align*}
For any event $B$ measurable at $\tau\wedge n$, applying the data-processing
inequality to its indicator yields
\[
  \sum_{k=1}^K \E_\theta[N_k((\tau\wedge n)+1)]\,d_k
  \ge \kl\bigl(\Prob_\theta(B),\Prob_{\theta'}(B)\bigr).
\]
This is the bounded-time change-of-measure inequality of
\citet[Lemma~1]{kaufmann2016complexity}.

Apply the inequality to $B_n=\{\tau\le n,\,\widehat a_{\mathrm{out}}=\astar(\theta)\}$. As $n\to\infty$,
the counts increase to $N_k(\tau+1)$ and $B_n$ increases to
$\{\tau<\infty,\,\widehat a_{\mathrm{out}}=\astar(\theta)\}$. By
\eqref{eq:delta-pac-general}, the latter event has probability at least
$1-\delta$ under $\theta$ and at most $\delta$ under $\theta'$. Monotone
convergence and lower semicontinuity of binary KL therefore give
\begin{equation}
  \sum_{k:\,d_k>0}\E_\theta[N_k(\tau+1)]\,d_k
  \ge \inf_{p\ge1-\delta,\;q\le\delta}\kl(p,q)
  =\kl(1-\delta,\delta)>0.
  \label{eq:lb-strict-alternative}
\end{equation}
The infimum occurs at $p=1-\delta$ and $q=\delta$ since, for $0<q<p<1$,
\[
  \partial_p\kl(p,q)=\log\frac{p(1-q)}{q(1-p)}>0,
  \qquad
  \partial_q\kl(p,q)=\frac{q-p}{q(1-q)}<0.
\]
The bound also applies when an expected count is infinite.

For the sample-size bound it suffices to consider $\E_\theta[\tau]<\infty$.
By \eqref{eq:lb-strict-alternative}, this expectation is positive.
Since $\sum_k N_k(\tau+1)=\tau$, the weights
$\bar w_k=\E_\theta[N_k(\tau+1)]/\E_\theta[\tau]$ sum to one.
Taking the infimum over strict alternatives gives
\[
  \kl(1-\delta,\delta)
  \le \E_\theta[\tau]D^\circ(\bar w,\theta)
  \le \E_\theta[\tau]\sup_{w\in\SigK}D^\circ(w,\theta)
  =\frac{\E_\theta[\tau]}{T^\circ(\theta)} .
\]
Here the supremum is positive by the displayed inequality and finite
because the exchanged instance has finite KL cost for every arm.

The weighted KL cost in \eqref{eq:exact-information-rate} is
continuous in the alternative parameter by \eqref{eq:one-arm-kl}.
Under Assumption~\ref{asm:alternative-closure}, taking its infimum
over $\Alt^\circ(\theta)$ or its closure $\Alt(\theta)$ gives the same
value. Hence $D^\circ(w,\theta)=D(w,\theta)$ for every $w$, and
$T^\circ(\theta)=\Tstar(\theta)$.
\end{proof}

\subsection{Proof of Lemma~\ref{lem:lf-expansions}}
\label{app:lf-expansions}
\label{app:lf-differentiability}

\begin{proof}
Let $Y=(Y_1,\ldots,Y_K)$ contain one independent draw from each arm, and
let $W_j=\{y\in\mathcal Y^K:y_j>\max_{\ell\ne j}y_\ell\}$. By
\eqref{eq:reward-density},
\[
  \Pwin_j(\lambda)=e^{-\sum_k\logpart(\lambda_k)}
  \int_{W_j}\exp\!\left\{\sum_k\langle\lambda_k,\suf(y_k)\rangle\right\}
  \,d\mu^{\otimes K}(y).
\]
The integral is a Laplace transform bounded by $e^{\sum_k\logpart(\lambda_k)}$,
the integral over $\mathcal Y^K$. It is finite on a neighborhood of
each point in $(\operatorname{int}\ThetaSet)^K$, so it is smooth there
and we may differentiate under the integral. Only the density of arm
$k$ depends on $\theta_k$, giving
\begin{equation}
  \begin{aligned}
  \nabla_{\theta_k}\Pwin_j(\theta)
    &=\int_{W_j}\nabla_{\theta_k} f(y_k;\theta_k)
      \prod_{\ell\ne k}f(y_\ell;\theta_\ell)\,d\mu^{\otimes K}(y)\\
    &=\E_\theta\!\left[\mathbf 1\{Y\in W_j\}
      \bigl(\suf(Y_k)-\nabla\logpart(\theta_k)\bigr)\right].
  \end{aligned}
  \label{eq:score-gradient-proof}
\end{equation}

Choose a compact neighborhood $\mathcal U$ of $\ThetaSet_{\mathrm c}$ inside
$\operatorname{int}\ThetaSet$. For $G_{m,a}=\Pwin_m-\Pwin_a$, smoothness gives
\[
  M=\max_{a\ne m}\sup_{\lambda\in\mathcal U^K}\|\nabla^2G_{m,a}(\lambda)\|<\infty,
  \qquad L=\sup_{u\in\mathcal U}\|\nabla^3\logpart(u)\|<\infty.
\]
For all sufficiently small $h$, the segment from $\theta$ to $\theta+h$
lies in $\mathcal U^K$. Fix $a=\astar(\theta)$ and $m\ne a$. Since
$G_{m,a}(\theta)=-\Delta_m$ and $\nabla_{\theta_k}G_{m,a}(\theta)=g_{k,m}$,
Taylor's theorem gives
\[
  \left|G_{m,a}(\theta+h)+\Delta_m-\sum_{k=1}^K g_{k,m}^{\top}h_k\right|
  \leq \frac{M}{2}\|h\|^2.
\]

For each arm $k$, Taylor's theorem applied to \eqref{eq:one-arm-kl},
with $\IG(\theta_k)=\nabla^2\logpart(\theta_k)$, gives
\begin{equation}
  \begin{aligned}
    \KL(\nu_{\theta_k},\nu_{\theta_k+h_k})
    &=\logpart(\theta_k+h_k)-\logpart(\theta_k)
      -\nabla\logpart(\theta_k)^\top h_k\\
    &=\tfrac12 h_k^\top\IG(\theta_k)h_k+R_k,
    \qquad |R_k|\leq \tfrac{L}{6}\|h_k\|^3 .
  \end{aligned}
  \label{eq:fisher-kl-expansion}
\end{equation}
Both bounds are uniform over admissible instances and challengers.
\end{proof}

\subsection{Proof of Proposition~\ref{prop:h_solution}}
\label{app:lf-projection-proof}

\begin{proof}
Fix the challenger $m$ and write $I_k=\IG(\theta_k)$ and
$C_m=C_m(w,\theta)$. For any feasible $h$, Cauchy--Schwarz gives
\begin{align*}
  \Delta_m^2
  &\leq \left(\sum_{k=1}^K g_{k,m}^\top h_k\right)^2
     =\left(
     \sum_{k=1}^K
     \left(w_k^{-1/2}I_k^{-1/2}g_{k,m}\right)^\top
     \left(w_k^{1/2}I_k^{1/2}h_k\right)
     \right)^2\\
  &\leq \left(\sum_{k=1}^K \frac{q_{k,m}}{w_k}\right)
     \left(\sum_{k=1}^K w_k h_k^\top I_k h_k\right).
\end{align*}
Since at least one $g_{k,m}$ is nonzero, $C_m>0$. The objective is
therefore at least $\Delta_m^2/(2C_m)$.
To attain this lower bound, set $\rho=\Delta_m/C_m$ and take
\begin{equation}
  h_{k,m}^{\mathrm{LF}}=\frac{\rho}{w_k}I_k^{-1}g_{k,m}.
  \label{eq:inner-direction}
\end{equation}
Substitution gives
\begin{align}
  \sum_{k=1}^K g_{k,m}^\top h_{k,m}^{\mathrm{LF}}
  &=\rho\sum_{k=1}^K\frac{q_{k,m}}{w_k}
    =\rho C_m=\Delta_m,\notag\\
  \frac12\sum_{k=1}^K w_k(h_{k,m}^{\mathrm{LF}})^\top I_k h_{k,m}^{\mathrm{LF}}
  &=\frac{\rho^2}{2}\sum_{k=1}^K\frac{q_{k,m}}{w_k}
    =\frac{\rho^2 C_m}{2}
    =\frac{\Delta_m^2}{2C_m}.
  \label{eq:lf-inner-closed-form}
\end{align}
Thus \eqref{eq:inner-direction} is feasible and attains
the lower bound. The objective is strictly convex
because each $w_k I_k$ is positive definite. The feasible halfspace
is convex, so the minimizer is unique.
\end{proof}

\subsection{Proof of Corollary~\ref{corollary:strict_increases}}
\label{app:restricted-projection-proof}

\begin{proof}
Setting $h_r=0$ in \eqref{eq:lf-projection} restricts both sums to
$k\ne r$. If all those arms have zero sensitivity, the restricted
constraint is $0\geq\Delta_m>0$, so the problem is infeasible.
Otherwise, let $C_{-r}=\sum_{k\ne r}q_{k,m}/w_k>0$. The remaining
arms retain their original weights. For any feasible perturbation,
Cauchy--Schwarz gives
\[
  \Delta_m^2
  \le \left(\sum_{k\ne r}g_{k,m}^{\top}h_k\right)^2
  \le C_{-r}\sum_{k\ne r}w_k h_k^{\top}I_k h_k.
\]
Thus the restricted cost is at least $\Delta_m^2/(2C_{-r})$.
To attain it, take $h_k=\Delta_m I_k^{-1}g_{k,m}/(w_k C_{-r})$
for $k\ne r$ and keep $h_r=0$. Since $g_{k,m}^{\top}I_k^{-1}g_{k,m}=q_{k,m}$,
\begin{align*}
  \sum_{k\ne r}g_{k,m}^{\top}h_k
    &=\frac{\Delta_m}{C_{-r}}\sum_{k\ne r}\frac{q_{k,m}}{w_k}
      =\Delta_m,\\
  \frac12\sum_{k\ne r}w_k h_k^{\top}I_k h_k
    &=\frac{\Delta_m^2}{2C_{-r}^2}\sum_{k\ne r}\frac{q_{k,m}}{w_k}
      =\frac{\Delta_m^2}{2C_{-r}}.
\end{align*}
Dividing this cost by the unrestricted cost in
\eqref{eq:lf-inner-closed-form} gives
\[
  \frac{\sum_k q_{k,m}/w_k}{\sum_{k\ne r}q_{k,m}/w_k}
  =1+\frac{q_{r,m}/w_r}{\sum_{k\ne r}q_{k,m}/w_k}
  \geq 1.
\]
The inequality is strict if $q_{r,m}>0$.
\end{proof}

\subsection{Proof of Proposition~\ref{prop:allocation-convergence}}
\label{app:tracking-proof}
\label{app:tracking}

\begin{proof}
For $t>t_0$, let $d_k(t)$ be the difference between the target and
actual numbers of pulls of arm $k$ through round $t-1$,
\[
  d_k(t)=n_0+\sum_{s=t_0+1}^{t-1}p_k(s)-N_k(t).
\]
Then $d_k(t_0+1)=0$ and $\sum_k d_k(t)=0$. By
\eqref{eq:c-tracking-choice}, the selected arm satisfies
\[
  d_{A_t}(t)+p_{A_t}(t)
  =\max_k\{d_k(t)+p_k(t)\}
  \geq \frac1K\sum_k\{d_k(t)+p_k(t)\}=\frac1K.
\]
The update $d_k(t+1)=d_k(t)+p_k(t)-\1\{A_t=k\}$ therefore gives
$d_{A_t}(t+1)\geq 1/K-1$. Every other deficit can only increase.
By induction $d_k(t)\geq 1/K-1$ for every $k,t$ after initialization.
Since $d_k(t)=-\sum_{j\ne k}d_j(t)$, it follows that
\[
  -\frac{K-1}{K}\leq d_k(t)\leq \frac{(K-1)^2}{K},
  \qquad |d_k(t)|\leq K-1.
\]

The projection in \eqref{eq:tracking-target} gives
$p_k(s)\geq\varepsilon_s=1/(2\sqrt{K^2+s})$. Since this floor is
decreasing,
\begin{align*}
 N_k(t)&\geq n_0-(K-1)+\sum_{s=t_0+1}^{t-1}\varepsilon_s\\
 &\geq n_0-(K-1)+\int_{t_0+1}^{t}\frac{du}{2\sqrt{K^2+u}}\\
 &=n_0-(K-1)+\sqrt{K^2+t}-\sqrt{K^2+t_0+1}.
\end{align*}
This proves \eqref{eq:exploration-bound}, for example with
$c_{K,n_0}=K-1+\sqrt{K^2+t_0+1}$. Every arm is therefore sampled
infinitely often. By consistency and continuity,
$u(s):=\wLF(\htheta(s))\to\wLF(\theta)$ almost surely.

For any $w\in\SigK$, $(1-K\varepsilon_s)w+\varepsilon_s\mathbf1$
is feasible for the projection in \eqref{eq:tracking-target}. Taking
$w=\widetilde w(s)$ and using the definition of Euclidean projection gives
\[
 \|p(s)-\widetilde w(s)\|_2
 \leq K\varepsilon_s\|\widetilde w(s)-\mathbf1/K\|_2
 \leq 2K\varepsilon_s.
\]
Since $\varepsilon_s\to0$, Ces\'aro averaging and \eqref{equ:condition}
give, almost surely,
\[
 \frac{1}{t-1}\sum_{s=t_0+1}^{t-1}\|p(s)-u(s)\|_2
 \leq\frac{1}{t-1}\sum_{s=t_0+1}^{t-1}
 \bigl(2K\varepsilon_s+\|\widetilde w(s)-u(s)\|_2\bigr)\to0.
\]
Substituting $p_k(s)=u_k(s)+(p_k(s)-u_k(s))$ in the definition of
$d_k(t)$ gives
\[
 \left|N_k(t)-\sum_{s=t_0+1}^{t-1}u_k(s)\right|
 \le n_0+|d_k(t)|+\sum_{s=t_0+1}^{t-1}\|p(s)-u(s)\|_2=o(t).
\]
Divide by $t-1$. Since $u_k(s)\to\wLF_k(\theta)$, its Ces\'aro
average has the same limit, and hence $N_k(t)/(t-1)\to\wLF_k(\theta)$.
\end{proof}

\subsection{Proof of Proposition~\ref{prop:erroneous-stopping}}
\label{app:erroneous-stopping-proof}
\label{app:joint-threshold}

\begin{proof}
\emph{Mixture martingale.}
Fix $\theta\in\ThetaSet_0$ and continue sampling predictably after stopping.
Fix the radius $\rho>0$ and enlarged compact set
$\widetilde\Theta$ from Appendix~\ref{app:threshold-growth}.
The set contains the closed $\rho$-neighborhood of $\ThetaSet_{\mathrm c}$
and lies inside the natural parameter space. Let $q$ be the uniform
probability measure on $\widetilde\Theta$ and let $L_\rho$ be the Hessian
bound in \eqref{eq:calibration-constant}. Write $v_d$ for the volume
of the unit ball in $\mathbb R^d$.
Write $Y_{k,(i)}$ for the $i$th observation from arm $k$. For $u\in\widetilde\Theta$, define
\begin{equation}
  W_{k,n}(u)=\prod_{i=1}^{n}\frac{f(Y_{k,(i)};u)}{f(Y_{k,(i)};\theta_k)},
  \qquad W_{k,0}(u)=1,\qquad M_{k,n}=\int W_{k,n}(u)\,q(\mathrm du).
  \label{eq:arm-mixture}
\end{equation}
For fixed $\lambda\in\widetilde\Theta^K$, the likelihood ratio through
round $t-1$ is
\[
  L_\lambda(t)=\prod_{s=1}^{t-1}
  \frac{f(Y_{A_s,s};\lambda_{A_s})}{f(Y_{A_s,s};\theta_{A_s})}
  =\prod_{k=1}^K W_{k,N_k(t)}(\lambda_k).
\]
Given $\calF_{t-1}$, the arm $A_t$ is known and $Y_{A_t,t}$ has density
$f(\cdot;\theta_{A_t})$. Thus
\[
  \E_\theta[L_\lambda(t+1)\mid\calF_{t-1}]
  =L_\lambda(t)\int_{\mathcal Y} f(y;\lambda_{A_t})\,\mathrm d\mu(y)
  =L_\lambda(t).
\]
By conditional Tonelli's theorem, the mixture
\[
  \mathcal M(t)=\int L_\lambda(t)\,q^{\otimes K}(\mathrm d\lambda)
  =\prod_{k=1}^K M_{k,N_k(t)}
\]
is a nonnegative martingale with $\mathcal M(1)=1$.

\emph{Lower bound on the mixture.}
Fix a round $t$ and an arm $k$ with $n=N_k(t)>0$. For this history,
let $x=\htheta_k(t)$, $s_k(t)=\overline{\suf}_{k,n}-\nabla\logpart(x)$,
and $\ell(u)=\log W_{k,n}(u)$, where $\overline{\suf}_{k,n}$ is the average
sufficient statistic of the arm. By \eqref{eq:reward-density}
and \eqref{eq:one-arm-kl},
\begin{align}
  \ell(u)&=n\bigl[\langle u-\theta_k,\overline{\suf}_{k,n}\rangle
                     -\logpart(u)+\logpart(\theta_k)\bigr],\label{eq:arm-lr}\\
  \ell(x)&=n\KL(\nu_x,\nu_{\theta_k})-n\langle\theta_k-x,s_k(t)\rangle
          \geq n\KL(\nu_x,\nu_{\theta_k})-B_k(t).\label{eq:center-lower}
\end{align}
The inequality uses $\theta_k\in\ThetaSet_{\mathrm c}$ in
$B_k(t)=n\sup_{v\in\ThetaSet_{\mathrm c}}\langle v-x,s_k(t)\rangle$.

Set $r_n=\rho/\sqrt{n+1}$ and
$H=\{h\in\mathbb R^d:\|h\|\leq r_n,\ \langle h,s_k(t)\rangle\geq0\}$.
Then $x+H\subseteq\widetilde\Theta$ and
$\operatorname{Leb}(H)\geq v_d r_n^d/2$, including when $s_k(t)=0$.
For $h\in H$, \eqref{eq:arm-lr} and \eqref{eq:one-arm-kl} give the
first equality below. Taylor's theorem bounds the KL term by
$L_\rho\|h\|^2/2$, with $L_\rho$ from \eqref{eq:calibration-constant}. Hence
\[
  \begin{aligned}
    \ell(x+h)-\ell(x)
      &=n\langle h,s_k(t)\rangle-n\KL(\nu_x,\nu_{x+h})\\
      &\geq-\tfrac12 nL_\rho r_n^2
       =-\tfrac12 L_\rho\rho^2\frac{n}{n+1}
       \geq-\tfrac12L_\rho\rho^2.
  \end{aligned}
\]
Restricting the integral in \eqref{eq:arm-mixture} to $x+H$ gives
\begin{equation}
  M_{k,n}\geq
  \frac{\operatorname{Leb}(H)}{\operatorname{Leb}(\widetilde\Theta)}
  e^{\ell(x)-L_\rho\rho^2/2}
  \geq c_\rho(n+1)^{-d/2}e^{\ell(x)}.
  \label{eq:arm-mixture-lower}
\end{equation}
The half-ball may depend on the observed history, including data from
other arms. The mixing measure $q$ remains fixed.

\emph{Calibration and error at stopping.}
Combining \eqref{eq:center-lower} and \eqref{eq:arm-mixture-lower} with
$\overline B_k(t)\geq B_k(t)$ yields
\[
  \log M_{k,n}\geq n\KL(\nu_x,\nu_{\theta_k})
        -\tfrac d2\log(n+1)+\log c_\rho-\overline B_k(t).
\]
This also holds for $n=0$, since $M_{k,0}=1$, we set
$\overline B_k(t)=0$, and $c_\rho\leq1/2$ by \eqref{eq:calibration-constant}.
Let 
\[
S_\theta(t)=\sum_k N_k(t)\KL(\nu_{\htheta_k(t)},\nu_{\theta_k}).
\]
Summing over arms and using \eqref{eq:calibrated-threshold} gives
\[
  \log\mathcal M(t)\geq S_\theta(t)-c_{\mathrm{half},\delta}(t)+\log(1/\delta).
\]
Ville's inequality \citep{ville1939etude} now yields
\begin{equation}
  \Prob_\theta\!\left(\exists t\geq1:\ S_\theta(t)\geq c_{\mathrm{half},\delta}(t)\right)
  \leq\Prob_\theta\!\left(\sup_{t\geq1}\mathcal M(t)\geq1/\delta\right)\leq\delta.
  \label{eq:joint-calibration}
\end{equation}

For $\theta\in\ThetaSet_0^\star$, an incorrect stop at round
$t=\tau_\delta+1$ means that the true winner $a=\astar(\theta)$ satisfies
$\Pwin_a(\theta)>\Pwin_{\ha_t}(\theta)$. Thus $\theta$ is feasible in
\eqref{eq:full-glr-statistic}, and the stopping rule gives
\[
  c_{\mathrm{half},\delta}(t)\leq\underline{\Lambda}(t)\leq\Lambda(t)\leq S_\theta(t).
\]
By \eqref{eq:joint-calibration}, the probability of an incorrect stop
is at most $\delta$. The same implication holds for any calibrated threshold.
\end{proof}

\subsection{Proof of Proposition~\ref{prop:positive-information-rate}}
\label{app:positive-information-rate}

\begin{proof}
Fix $\theta\in\ThetaSet_0^\star$ and let $a=\astar(\theta)$.
Choose a nonzero $v$ as in the proposition and define
$H(y):=v^\top\suf(y)$ for $y\in\mathcal Y$.
Write $F_k$ for the distribution function of $Y_k$.
For any $z$ with $0<F_k(z)<1$, define
\begin{align*}
 b_k(z)
:=\operatorname{Cov}_\theta\!\left(\1\{Y_k>z\},H(Y_k)\right)=\int_{x\le z<y}\bigl[H(y)-H(x)\bigr]\,dF_k(x)\,dF_k(y)>0.
\end{align*}
The integrand is nonnegative. Equality would give $H(x)=H(y)$ for
almost every pair across the cut, forcing $H(Y_k)$ to be constant,
whereas $\operatorname{Var}_\theta(H(Y_k))=v^\top I_kv>0$.

Let $M_{-k}=\max_{\ell\ne k}Y_\ell$ and let $J_{-k}$ be the
arm attaining that maximum. The arm laws are continuous and mutually
absolutely continuous, so $0<F_k(M_{-k})<1$ almost surely.
Write $S_k=H(Y_k)-\E_\theta[H(Y_k)]$. For $0<F_k(z)<1$,
\[
  \E_\theta[S_k\1\{Y_k>z\}]=b_k(z),\qquad
  \E_\theta[S_k\1\{Y_k\le z\}]=-b_k(z).
\]
Arm $k$ wins when $Y_k>M_{-k}$. Otherwise the winner is $J_{-k}$
almost surely. Since $Y_k$ is independent of the other rewards,
conditioning on them in \eqref{eq:score-gradient-proof} gives
\begin{align*}
 v^\top\nabla_{\theta_k}\Pwin_k(\theta)
   &=\E_\theta[b_k(M_{-k})]>0,\\
 v^\top\nabla_{\theta_k}\Pwin_j(\theta)
   &=-\E_\theta[\1\{J_{-k}=j\}\,b_k(M_{-k})]\le 0
     \qquad(j\ne k).
\end{align*}
Thus, for $g_{k,m}=\nabla_{\theta_k}(\Pwin_m-\Pwin_a)(\theta)$ and
$q_{k,m}$ in \eqref{eq:fisher-sensitivity},
\[
 v^\top g_{m,m}>0,\qquad v^\top g_{a,m}<0
 \quad\Longrightarrow\quad q_{m,m}>0,\quad q_{a,m}>0
 \qquad(m\ne a).
\]

If $w_k=0$, take $m=k$ when $k\ne a$ and any $m\ne a$
when $k=a$. Since $g_{k,m}\ne0$, the choice
$h_k=\Delta_m g_{k,m}/\norm{g_{k,m}}^2$ and $h_\ell=0$ for $\ell\ne k$
gives, in \eqref{eq:lf-projection},
\[
  \sum_\ell g_{\ell,m}^\top h_\ell=\Delta_m,
  \qquad 0\le\DLF(w,\theta)\le\tfrac12 w_k h_k^\top I_k h_k=0.
\]
For positive weights, \eqref{eq:lf-inner-closed-form} gives
\[
  \DLF(w,\theta)=\min_{m\ne a}
    \frac{\Delta_m^2}{2\sum_{k=1}^K q_{k,m}/w_k}>0.
\]
Hence every maximizing allocation $w$ satisfies $\min_k w_k>0$.
Every weak alternative changes at least one arm's law.
By continuity of KL and compactness of $\Alt(\theta)$,
\eqref{eq:exact-information-rate} gives
\[
  D(w,\theta)\ge
  \bigl(\min_k w_k\bigr)\min_{\lambda\in\Alt(\theta)}
  \sum_{k=1}^K\KL(\nu_{\theta_k},\nu_{\lambda_k})>0.
\]
\end{proof}

\subsection{Proof of Proposition~\ref{prop:exact-statistic-limit}}

\begin{proof}
Work on a sample path where the estimates and sampling proportions
converge as assumed. Since $a=\astar(\theta)$ is the unique winner and
the winner probabilities are continuous by Lemma~\ref{lem:lf-expansions},
\[
 \min_{m\ne a}\bigl[\Pwin_a(\htheta(t))-\Pwin_m(\htheta(t))\bigr]
 \longrightarrow
 \min_{m\ne a}\bigl[\Pwin_a(\theta)-\Pwin_m(\theta)\bigr]>0.
\]
Thus $\ha_t=a$ eventually. Write $w_t=N(t)/(t-1)$ and $w=\wLF(\theta)$,
so $w_t\to w$ by \eqref{eq:allocation-convergence}. The infima defining
$\Lambda(t)/(t-1)$ in \eqref{eq:full-glr-statistic} and $D(w,\theta)$
in \eqref{eq:exact-information-rate} are then over the same set $\Alt(\theta)$.
By \eqref{eq:one-arm-kl}, the one-arm KL divergence is uniformly continuous
and bounded by some $M<\infty$ on $\ThetaSet_{\mathrm c}^2$.
Bounding the difference of the infima by the largest difference of
their objectives gives
\begin{align*}
 \left|\frac{\Lambda(t)}{t-1}-D(w,\theta)\right|
 &\leq \sup_{\lambda\in\Alt(\theta)}
 \left|\sum_k\left[w_{t,k}\KL(\nu_{\htheta_k(t)},\nu_{\lambda_k})
                -w_k\KL(\nu_{\theta_k},\nu_{\lambda_k})\right]\right|\\
 &\leq \max_k\sup_{u\in\ThetaSet_{\mathrm c}}
    \left|\KL(\nu_{\htheta_k(t)},\nu_u)-\KL(\nu_{\theta_k},\nu_u)\right|
       +M\|w_t-w\|_1\longrightarrow 0.
\end{align*}
Multiplying by $(t-1)/t\to1$ gives \eqref{eq:exact-statistic-limit}.
\end{proof}

\subsection{Proof of Theorem~\ref{thm:pac}}
\label{app:termination-proof}

\begin{proof}
Write $D_{\mathrm{alg}}=D(\wLF(\theta),\theta)>0$. On the run that continues sampling,
\eqref{eq:exact-statistic-limit} and \eqref{eq:termination-conditions}
give, almost surely,
\begin{equation}
 \frac{\underline{\Lambda}(t)}{t-1}
 =\frac{t}{t-1}\left(\frac{\Lambda(t)}{t}
 -\frac{\Lambda(t)-\underline{\Lambda}(t)}{t}\right)\longrightarrow D_{\mathrm{alg}}.
 \label{eq:certified-statistic-limit}
\end{equation}
For fixed $\delta$, we also have $c_\delta(t)/(t-1)\to0$. Thus the
statistic exceeds the threshold for all sufficiently large $t$ on this run.
Since Algorithm~\ref{alg:main} checks every adaptive round and stops at
the first crossing, $\Prob_\theta(\tau_\delta<\infty)=1$.
By calibration, an incorrect stop has probability at most $\delta$,
as in the proof of Proposition~\ref{prop:erroneous-stopping}. Hence
\[
 \Prob_\theta(\widehat a_{\mathrm{out}}\ne\astar(\theta))
 =\Prob_\theta(\tau_\delta<\infty,\ \widehat a_{\mathrm{out}}\ne\astar(\theta))
 \leq\delta.
\]
\end{proof}

\vspace{-15pt}
\subsection{Proof of Theorem~\ref{thm:asconvergence}}
\label{app:as-stopping}
\label{app:sample-complexity}

\begin{proof}
Fix $c>1/D_{\mathrm{alg}}$. By \eqref{eq:exact-statistic-limit} and the
first limit in \eqref{eq:termination-conditions}, the certified statistic
satisfies \eqref{eq:certified-statistic-limit} on the common continuation.
Since $t_{\delta,c}-1=\lceil cL_\delta\rceil$, almost surely
\[
  \frac{\underline{\Lambda}(t_{\delta,c})}{L_\delta}
  =\frac{\underline{\Lambda}(t_{\delta,c})}{t_{\delta,c}-1}
   \frac{t_{\delta,c}-1}{L_\delta}\longrightarrow cD_{\mathrm{alg}}>1.
\]
Subtracting the threshold and applying
\eqref{eq:threshold-at-log-rounds} gives
\[
  \liminf_{\delta\to0}
    \frac{\underline{\Lambda}(t_{\delta,c})-c_\delta(t_{\delta,c})}{L_\delta}
    \ge cD_{\mathrm{alg}}-1>0.
\]
Thus the stopping condition holds at $t_{\delta,c}$ for all
sufficiently small $\delta$. Since every adaptive round is checked,
$\tau_\delta\leq t_{\delta,c}-1$.
It follows that
\[
  \limsup_{\delta\to0}\frac{\tau_\delta}{L_\delta}
  \leq \lim_{\delta\to0}\frac{\lceil cL_\delta\rceil}{L_\delta}=c.
\]
Taking $c=(1+1/m)/D_{\mathrm{alg}}$ for $m=1,2,\ldots$ gives the bound
$1/D_{\mathrm{alg}}$ on an event of probability one.
\end{proof}

\subsection{Proof of Theorem~\ref{thm:gaussian-near-tie}}
\label{app:gaussian-near-tie}

\begin{proof}
\emph{Step 1. Positive sensitivities at the tie.}
Keep the arm indices $a,b$ fixed at the tie $\theta^0$. Write $f_k,F_k$
for the Gaussian density and distribution function of arm $k$, and let
$M_{-k}=\max_{j\ne k}Y_j$.
Since $\partial_{\mu_k}F_k=-f_k$, conditioning on $M_{-k}$ and using
\eqref{eq:winner-prob-int} give
\[
  \partial_{\mu_k}P_k=\E_{\theta^0}[f_k(M_{-k})]>0,\qquad
  \partial_{\mu_k}P_\ell
  =-\int f_\ell f_k\prod_{j\notin\{k,\ell\}}F_j\,dy<0
  \quad(\ell\ne k).
\]
It follows that $\partial_{\mu_a}(P_a-P_b)>0$ and
$\partial_{\mu_b}(P_a-P_b)<0$.

For $k\ne a,b$, exchange $a,b$ if necessary in this step so that
$\sigma_a<\sigma_b$. Exchanging the labels changes the sign of the gap
but preserves its squared sensitivity. By \eqref{eq:winner-prob-int},
\[
  P_a-P_b=\int H(y)W(y)\,dy=0,\qquad
  H=f_aF_b-f_bF_a,\quad W=\prod_{j\ne a,b}F_j.
\]
Varying $\mu_k$ changes only $W$. We first locate the change of sign
of $H$. Set $R=f_a/f_b$ and $J=F_a-RF_b$, so that $H=-f_bJ$. Since
$(\log R)''=\sigma_b^{-2}-\sigma_a^{-2}<0$, $R$ increases to a unique
maximum at $y_R$ and then decreases to zero. Also $R(-\infty)=0$ and
\[
  J'=-R'F_b,\qquad J(y)=-\int_{-\infty}^{y}R'(z)F_b(z)\,dz<0
  \quad(y\le y_R).
\]
On $(y_R,\infty)$, $J$ increases strictly to $1$, so it has a unique
zero $y_0$. Hence $H$ is positive to the left of $y_0$ and negative to
its right. To see why $r_k=f_k/F_k$ is strictly decreasing, use the
Gaussian identity $(z-\mu_k)f_k(z)=-\sigma_k^2 f_k'(z)$. It gives
\begin{align*}
  \int_{-\infty}^y(z-\mu_k)f_k(z)\,dz
    &=-\sigma_k^2 f_k(y),\\
  \sigma_k^2(\log r_k)'(y)
    &=\mu_k-y-\sigma_k^2 r_k(y)
     =\frac{\int_{-\infty}^y(z-y)f_k(z)\,dz}{F_k(y)}<0.
\end{align*}
Since $\partial_{\mu_k}W=-Wr_k$ and $\int HW\,dy=0$ at the tie,
\[
  \begin{aligned}
  \partial_{\mu_k}(P_a-P_b)
   &=-\int H(y)W(y)r_k(y)\,dy\\
   &=-\int H(y)W(y)\{r_k(y)-r_k(y_0)\}\,dy<0.
  \end{aligned}
\]
The two factors $H(y)$ and $r_k(y)-r_k(y_0)$ have the same sign on
each side of $y_0$. The integral is finite since $0<W\le1$,
$Wr_k\le f_k$, and $|H|\le f_a+f_b$.

Thus each mean derivative is nonzero at the tie. For fixed
$v_k=\sigma_k^2$, the natural parameter is
$\theta_k=(\mu_k/v_k,-1/(2v_k))$, so
\[
\partial_{\mu_k}(P_b-P_a)=v_k^{-1}\partial_{\theta_{k,1}}(P_b-P_a).
\]
The gradient in each arm's natural parameter is therefore nonzero at $\theta^0$.
Let $q_k(\theta^0)$ be its Fisher sensitivity from \eqref{eq:fisher-sensitivity}.
By positive definiteness of $I$, continuity, and finiteness of $K$, there
are constants $\underline q,\overline q>0$ such that
\begin{equation}
  q_k^{(n)}\to q_k(\theta^0)>0,\qquad
  \underline q\le q_k^{(n)}\le \overline q\quad(k\in[K],\ n\text{ sufficiently large}).
  \label{eq:audit-all-positive-scores}
\end{equation}

\emph{Step 2. Compare the exact and Fisher costs for challenger $b$.}
Use the original indices, with $a$ the winner at $\theta^{(n)}$. Write
$g_k^{(n)}=g_{k,b}(\theta^{(n)})$, $I_k^{(n)}=I(\theta_k^{(n)})$, and let
$D_m(w)$ denote the exact cost in \eqref{eq:exact-information-rate}
restricted to $\Alt_m(\theta^{(n)})$. For an interior allocation $w$, set
\[
  \begin{aligned}
    u      &=\min_k w_k,                  & C_n(w)   &=\sum_k \frac{q_k^{(n)}}{w_k},\\
    L_n(w) &=\frac{\Delta_n^2}{2C_n(w)},   & Q_n(w,h) &=\frac12\sum_k w_k h_k^\top I_k^{(n)}h_k.
  \end{aligned}
\]
We show that $D_b(w)/L_n(w)=1+O(\Delta_n)$ uniformly over these $w$.
By Proposition~\ref{prop:h_solution}, the Fisher perturbation has components
$h_k^{\mathrm{LF}}=\Delta_n (I_k^{(n)})^{-1}g_k^{(n)}/(w_k C_n(w))$.
Substituting $q_k^{(n)}=(g_k^{(n)})^\top (I_k^{(n)})^{-1}g_k^{(n)}$ gives
\begin{align*}
  \sum_k (g_k^{(n)})^\top h_k^{\mathrm{LF}}
    &=\frac{\Delta_n}{C_n(w)}\sum_k\frac{q_k^{(n)}}{w_k}
      =\Delta_n,\\
  Q_n(w,h^{\mathrm{LF}})
    &=\frac{\Delta_n^2}{2C_n(w)^2}\sum_k\frac{q_k^{(n)}}{w_k}
      =L_n(w).
\end{align*}
Since $w_k C_n(w)\ge q_k^{(n)}\ge \underline q$ and
$(I_k^{(n)})^{-1}g_k^{(n)}$ is bounded, $\|h^{\mathrm{LF}}\|\le C_h\Delta_n$
for a constant $C_h$. Taking an arm with weight $u$ gives
$C_n(w)\ge \underline q/u$, so $L_n(w)\le u\Delta_n^2/(2\underline q)$.

Choose $r>0$ so that $\overline B(\theta^0,2r)\subset\ThetaSet_0$ and
both $a$ and $b$ have larger winner probabilities than all other arms
throughout this ball. By Lemma~\ref{lem:lf-expansions}, the gap
$G=P_b-P_a$ satisfies
\[
  \left|G(\theta^{(n)}+h)+\Delta_n-\sum_k (g_k^{(n)})^\top h_k\right|
    \le C_G\|h\|^2
\]
for sufficiently small $h$. To obtain an upper bound on $D_b(w)$, we
increase the Fisher perturbation enough to close the exact gap. Let
$h^+=(1+c\Delta_n)h^{\mathrm{LF}}$ with $c>4C_G C_h^2$. For large $n$,
$\|h^+\|\le2C_h\Delta_n$ and $\theta^{(n)}+h^+\in B(\theta^0,2r)$.
The gap at this point satisfies
\[
  \begin{aligned}
  G(\theta^{(n)}+h^+)
    &\ge -\Delta_n+(1+c\Delta_n)\Delta_n-C_G\|h^+\|^2\\
    &\ge (c-4C_G C_h^2)\Delta_n^2>0.
  \end{aligned}
\]

Let $\mathcal K_n(w,h)=\sum_k w_k\KL(\nu_{\theta_k^{(n)}},
\nu_{\theta_k^{(n)}+h_k})$. The compact convex hull of
$\ThetaSet_{\mathrm c}$ lies in the Gaussian natural parameter domain
$\mathbb R\times(-\infty,0)$, where $I$ is positive definite.
Thus its smallest eigenvalue on the hull is bounded below by
$\lambda_0>0$. By \eqref{eq:one-arm-kl},
integration of the Hessian along each segment gives, for every
admissible $\theta^{(n)}+h$,
\begin{align*}
  \mathcal K_n(w,h)
  =\sum_k w_k\int_0^1(1-s)\,
      h_k^\top I(\theta_k^{(n)}+s h_k)h_k\,ds\ge \frac{\lambda_0}{2}\sum_k w_k\|h_k\|^2
   \ge \frac{\lambda_0 u}{2}\|h\|^2.
\end{align*}
For small $h$, \eqref{eq:fisher-kl-expansion} and the same eigenvalue
bound give
\[
  |\mathcal K_n(w,h)-Q_n(w,h)|
  \le C\sum_k w_k\|h_k\|^3
  \le \tfrac{2C}{\lambda_0}\max_k\|h_k\|\,Q_n(w,h).
\]
Since $h^+$ is feasible and $Q_n$ is quadratic in $h$,
\begin{align*}
  D_b(w)&\le\mathcal K_n(w,h^+)=(1+O(\Delta_n))Q_n(w,h^+)\\
        &=(1+O(\Delta_n))(1+c\Delta_n)^2 L_n(w)
         =(1+O(\Delta_n))L_n(w).
\end{align*}

For the lower bound, take an exact minimizer $h^*$, which exists by
compactness and continuity. Combining the preceding bounds gives
\[
  \frac{\lambda_0 u}{2}\|h^*\|^2
  \le \mathcal K_n(w,h^*)=D_b(w)
  \le (1+O(\Delta_n))L_n(w)=O(u\Delta_n^2).
\]
Dividing by $u>0$ shows that $\|h^*\|=O(\Delta_n)$ uniformly in $w$.
Feasibility and the gap expansion therefore give
$\sum_k (g_k^{(n)})^\top h_k^*\ge\Delta_n-C_1\Delta_n^2>0$ for large $n$.
By Cauchy--Schwarz,
\[
  \left(\sum_k (g_k^{(n)})^\top h_k^*\right)^2
    \le \left(\sum_k\frac{q_k^{(n)}}{w_k}\right)
         \left(\sum_k w_k (h_k^*)^\top I_k^{(n)}h_k^*\right)
    =2C_n(w)Q_n(w,h^*).
\]
It follows that
\[
  Q_n(w,h^*)\ge\frac{(\Delta_n-C_1\Delta_n^2)^2}{2C_n(w)}
    =(1-C_1\Delta_n)^2L_n(w).
\]
The KL expansion gives $D_b(w)=\mathcal K_n(w,h^*)=(1+O(\Delta_n))Q_n(w,h^*)$.
Together with the upper bound, this proves the claimed uniform comparison.

\emph{Step 3. Minimize over challengers and maximize over allocations.}
We first show that $b$ attains both minima for every interior allocation $w$.
In this step we suppress the argument $\theta^{(n)}$ in the rates, gaps,
and sensitivities. For $m\notin\{a,b\}$, continuity and the strict gap
at $\theta^0$ give $\Delta_m\ge d_0>0$ and $\sum_k q_{k,m}\le M_q$ for
all large $n$. Also $q_{m,m}>0$ since the derivative formulas in
Step~1 give $\partial_{\mu_m}(P_m-P_a)>0$.
Every $\theta^{(n)}+h\in\Alt_m(\theta^{(n)})$ lies
outside $B(\theta^0,2r)$, so $\|h\|\ge r$ for large $n$. Dividing
the costs by $u=\min_k w_k$ gives
\begin{align*}
  \frac{D_m(w)}{u}
    &\ge \frac{\lambda_0}{2}
        \inf_{\theta^{(n)}+h\in\Alt_m(\theta^{(n)})}\|h\|^2
      \ge \frac{\lambda_0 r^2}{2},\\
  \frac{D_m^{\mathrm{LF}}(w)}{u}
    &=\frac{\Delta_m^2}{2\sum_k (u/w_k)q_{k,m}}
      \ge \frac{d_0^2}{2M_q}.
\end{align*}
For $b$, Step~2 gives a constant $C>0$ such that, uniformly in $w$,
\[
  \frac{\max\{D_b(w),D_b^{\mathrm{LF}}(w)\}}{u}
    \le (1+C\Delta_n)\frac{L_n(w)}{u}
    \le (1+C\Delta_n)\frac{\Delta_n^2}{2\underline q}\longrightarrow 0.
\]
Thus $D(w)=D_b(w)$ and $\DLF(w)=D_b^{\mathrm{LF}}(w)=L_n(w)$ for
all large $n$. For $K=2$, these identities hold because $b$ is the only
challenger.

At the minimizer $\theta^{(n)}+h^*$ from Step~2, $P_b\ge P_a$ and both
arms are ahead of all others. Increase $\mu_b$ by $\varepsilon>0$ at fixed
variance and denote the resulting parameter by $\lambda_\varepsilon$.
For small $\varepsilon$, it remains in $B(\theta^0,2r)$ and $b$ is the
unique winner since $\partial_{\mu_b}(P_b-P_a)>0$. By continuity of KL,
\[
  D(w)\le D^\circ(w)
  \le \lim_{\varepsilon\downarrow0}
       \mathcal K_n(w,\lambda_\varepsilon-\theta^{(n)})
  =\mathcal K_n(w,h^*)=D(w).
\]

For a boundary allocation $w$, let $w_\varepsilon=(1-\varepsilon)w+\varepsilon(1/K,\ldots,1/K)$,
where $0<\varepsilon<1$. Then $\min_k w_{\varepsilon,k}=\varepsilon/K$. Each rate
$R\in\{D,D^\circ,\DLF\}$ is an infimum of weighted sums of nonnegative
arm costs. Since $w_{\varepsilon,k}\ge(1-\varepsilon)w_k$, the interior bounds give
\[
  0\le (1-\varepsilon)R(w)\le R(w_\varepsilon)
  \le (1+C\Delta_n)L_n(w_\varepsilon)
  \le (1+C\Delta_n)\frac{\varepsilon\Delta_n^2}{2K\underline q}
  \xrightarrow[\varepsilon\downarrow0]{}0.
\]
Thus all three rates vanish on the boundary. Setting $L_n(w)=0$ there
gives, on the entire simplex,
\begin{equation}
  \begin{aligned}
    \DLF(w,\theta^{(n)})&=L_n(w),\\
    (1-C\Delta_n)L_n(w)&\le D(w,\theta^{(n)})\le(1+C\Delta_n)L_n(w).
  \end{aligned}
  \label{eq:audit-boundary-extension}
\end{equation}
Since $D^\circ(w)=D(w)$ for every $w$, maximizing over $w$ gives
$T^\circ(\theta^{(n)})=T^\star(\theta^{(n)})$ for large $n$.

It remains to maximize $L_n$. Its value is zero on the boundary and
positive in the interior, where Cauchy--Schwarz gives
\[
  \left(\sum_k\sqrt{q_k^{(n)}}\right)^2
    \le\left(\sum_k\frac{q_k^{(n)}}{w_k}\right)\left(\sum_k w_k\right)
    = C_n(w),
\]
with equality exactly when $w_k\propto\sqrt{q_k^{(n)}}$. Minimizing $C_n(w)$
maximizes $L_n(w)$, so the unique Fisher allocation and its rate are
\[
  w_k^{\mathrm{LF}}(\theta^{(n)})
    =\frac{\sqrt{q_k^{(n)}}}{\sum_j\sqrt{q_j^{(n)}}},\qquad
  L_n^\star:=\max_w L_n(w)=\frac{\Delta_n^2}{2(\sum_j\sqrt{q_j^{(n)}})^2}.
\]
By \eqref{eq:audit-boundary-extension}, the exact rate at this allocation
is at least $(1-C\Delta_n)L_n^\star$, and the optimal exact rate is at most
$(1+C\Delta_n)L_n^\star$. Taking their ratio gives
\[
  0\le 1-\gamma_{\mathrm{LF}}(\theta^{(n)})
  \le 1-\frac{(1-C\Delta_n)L_n^\star}{(1+C\Delta_n)L_n^\star}
  =\frac{2C\Delta_n}{1+C\Delta_n}=O(\Delta_n).
\]
\end{proof}

\subsection{Proof of Proposition~\ref{prop:gaussian-arm-bound}}
\label{app:gaussian-arm-bound}

\begin{proof}
Fix an arm $k$. At $\theta^{(n)}$, write
$g_k^{(n)}=\nabla_{\theta_k}(P_b-P_a)(\theta^{(n)})$ and
$I_k^{(n)}=\IG(\theta_k^{(n)})$. By \eqref{eq:audit-all-positive-scores},
$q_k^{(n)}=(g_k^{(n)})^\top (I_k^{(n)})^{-1}g_k^{(n)}$ is bounded above and away
from zero uniformly in $k$ for large $n$. To change the gap by one unit
in the linear approximation, use the direction
\[
  v_k^{(n)}=\frac{(I_k^{(n)})^{-1}g_k^{(n)}}{q_k^{(n)}},\qquad
  (g_k^{(n)})^\top v_k^{(n)}=1,\qquad
  (v_k^{(n)})^\top I_k^{(n)}v_k^{(n)}=\frac{1}{q_k^{(n)}}.
\]
Set $h_k=(1+c\Delta_n)\Delta_n v_k^{(n)}$, $h_j=0$ for $j\ne k$, and
$\lambda^{(n)}=\theta^{(n)}+h$. The directions $v_k^{(n)}$ are uniformly
bounded by continuity and the lower bound on $q_k^{(n)}$. Hence
$\|h_k\|\le H\Delta_n$ whenever $c\Delta_n\le1$, with $H$ independent
of $c,k,n$. Lemma~\ref{lem:lf-expansions} then gives, for a uniform
remainder constant $M$,
\[
  (P_b-P_a)(\lambda^{(n)})
  \ge -\Delta_n+(g_k^{(n)})^\top h_k-M\|h_k\|^2
  \ge (c-MH^2)\Delta_n^2 .
\]
Choose $c>MH^2$. Since $\lambda^{(n)}\to\theta^0$ and $\theta^0$ is
interior, the perturbation is admissible for large $n$. At $\theta^0$,
only $a$ and $b$ tie for first place. By continuity and the strict
inequality above, $b$ is the unique winner at $\lambda^{(n)}$.

Only arm $k$ contributes to the change-of-measure bound
\eqref{eq:lb-strict-alternative}. Thus, for any $\delta$-PAC strategy,
\[
  \E_{\theta^{(n)}}[N_k(\tau_\delta+1)]\,
  \KL(\nu_{\theta_k^{(n)}},\nu_{\lambda_k^{(n)}})
  \ge \kl(1-\delta,\delta).
\]
By \eqref{eq:fisher-kl-expansion} and the bounds on $q_k^{(n)}$,
\begin{align*}
  \KL(\nu_{\theta_k^{(n)}},\nu_{\lambda_k^{(n)}})
  &=\tfrac12(1+c\Delta_n)^2\Delta_n^2 (v_k^{(n)})^\top I_k^{(n)}v_k^{(n)}
    +O(\Delta_n^3)\\
  &=\frac{\Delta_n^2}{2q_k^{(n)}}\bigl[(1+c\Delta_n)^2+O(\Delta_n)\bigr]
    \le \frac{\Delta_n^2}{2q_k^{(n)}}(1+C\Delta_n).
\end{align*}
Combining the two bounds proves the result with $C$ independent of $k$,
$n$, and $\delta$. The coefficient of $\kl(1-\delta,\delta)/\Delta_n^2$
in the lower bound tends to $2q_k(\theta^0)$ for arm $k$.
\end{proof}

\section{Growth of the stopping thresholds}
\label{app:technical-details}
\label{app:lf_geometry}

Algorithm~\ref{alg:main} stops
when the certified lower bound $\underline{\Lambda}(t)$ reaches the
threshold $c_\delta(t)$. For fixed $\delta$, suppose that
$\underline{\Lambda}(t)/t$ converges to a positive limit as sampling
continues. If $c_\delta(t)/t\to0$, the statistic eventually exceeds the
threshold. This is the condition for almost-sure termination
in \eqref{eq:termination-conditions}. We show when the general threshold
in \eqref{eq:calibrated-threshold} and the two mixture thresholds used
in the experiments satisfy this condition.

\subsection{The calibrated threshold}
\label{app:threshold-growth}

To specify the constant $c_\rho$ in
\eqref{eq:calibrated-threshold}, choose $\rho>0$ and a compact set
$\widetilde\Theta\subset\operatorname{int}(\ThetaSet)$ containing the closed
$\rho$-neighborhood of $\ThetaSet_{\mathrm c}$. Such a choice is possible
because $\ThetaSet_{\mathrm c}$ is compact and lies in the interior of
the natural parameter space. Let $v_d$ be the volume of the unit ball
in $\mathbb R^d$, and let $\operatorname{Leb}(\widetilde\Theta)$ be the
volume of $\widetilde\Theta$. Set
\begin{equation}
  c_\rho=\frac{v_d\rho^d}{2\operatorname{Leb}(\widetilde\Theta)}
          e^{-L_\rho\rho^2/2},
  \qquad
  L_\rho=\sup_{\theta'\in\widetilde\Theta}
          \|\nabla^2\logpart(\theta')\|_{\mathrm{op}}.
  \label{eq:calibration-constant}
\end{equation}
For example, if
$\ThetaSet_{\mathrm c}=\prod_{j=1}^d[a_j,b_j]$, we can take
$\widetilde\Theta=\prod_{j=1}^d[a_j-\rho,b_j+\rho]$ for sufficiently
small $\rho>0$. Its volume is $\prod_{j=1}^d(b_j-a_j+2\rho)$.

Let $n=N_k(t)$ be the number of observations from arm $k$
before round $t$. For $n>0$, let
$x=\htheta_k(t)$ be the current estimate and let
$\overline{\suf}_{k,n}$ be the average sufficient statistic of arm $k$.
The gradient of its average log likelihood at $x$ and the corresponding
likelihood correction are
\[
  s_k(t)=\overline{\suf}_{k,n}-\nabla\logpart(x),
  \qquad B_k(t)=n\sup_{\theta'_k\in\ThetaSet_{\mathrm c}}
    \langle\theta'_k-x,s_k(t)\rangle.
\]
The threshold uses a verified upper bound $\overline B_k(t)\ge B_k(t)$.
If $\prod_{j=1}^d[a_j,b_j]$ contains $\ThetaSet_{\mathrm c}$, let $x_j$
and $s_j$ be the coordinates of $x$ and $s_k(t)$. The exact maximum
over this box is
\begin{equation}
  B^{\rm box}_k(t)
  :=n\sum_{j=1}^d\max\{(a_j-x_j)s_j,\,(b_j-x_j)s_j\}.
  \label{eq:box-likelihood-correction}
\end{equation}
When we use this box for certification, we take
$\overline B_k(t)\ge B^{\rm box}_k(t)\ge B_k(t)$.
The second inequality is an equality when the box is $\ThetaSet_{\mathrm c}$.
Whenever $N_k(t)=0$, set $B_k(t)=B^{\rm box}_k(t)=\overline B_k(t)=0$.

A sufficient condition for \eqref{eq:threshold-at-log-rounds}
is the following uniform bound. As in Section~\ref{sec:sample-complexity},
write $L_\delta=\log(1/\delta)$ and $D_{\mathrm{alg}}=D(w^{\mathrm{LF}}(\theta),\theta)>0$.
Suppose that, almost surely, for every $b>0$ there are constants
$C_b<\infty$ and $\delta_b>0$ such that, for all $0<\delta\le\delta_b$
and every adaptive round $t\le bL_\delta$,
\begin{equation}
  c_\delta(t)\le L_\delta+C_b\log(1+t).
  \label{eq:threshold-growth}
\end{equation}
For each fixed $c>1/D_{\mathrm{alg}}$, take $b>c$. Then
$t_{\delta,c}=\lceil cL_\delta\rceil+1\le bL_\delta$ for all sufficiently
small $\delta$. Dividing \eqref{eq:threshold-growth} by $L_\delta$ at
this round gives \eqref{eq:threshold-at-log-rounds}, since
$\log(1+t_{\delta,c})/L_\delta\to0$.

Since $N_k(t)+1\leq t$, the calibrated threshold in
\eqref{eq:calibrated-threshold} satisfies
\[
 c_{\mathrm{half},\delta}(t)
 \leq \log(1/\delta)+\frac{Kd}{2}\log t-K\log c_\rho
       +\sum_{k=1}^K\overline B_k(t).
\]

If the estimate maximizes the likelihood over the convex
set $\ThetaSet_{\mathrm c}$, the first-order optimality condition gives
\[
 B_k(t)=n\sup_{\theta'_k\in\ThetaSet_{\mathrm c}}
 \langle\theta'_k-\htheta_k(t),s_k(t)\rangle=0.
\]
If this set is the box used in \eqref{eq:box-likelihood-correction},
then $B^{\rm box}_k(t)=0$. Taking the exact bound $\overline B_k(t)=0$
gives the logarithmic bound in \eqref{eq:threshold-growth}.
For approximate estimates, the condition
$\sum_k\overline B_k(t)=o(t)$ suffices for sublinear growth at
fixed $\delta$. The stronger condition
$\sum_k\overline B_k(t)=O(\log(1+t))$ along the continuation
suffices for the uniform bound in \eqref{eq:threshold-growth}. Any
additional increase in the threshold must satisfy the corresponding
growth condition.

Consistency controls the correction by making
$s_k(t)$ go to zero. If sampling continues,
\eqref{eq:exploration-bound} gives $N_k(t)\to\infty$ for every arm.
To see why the exact constrained maximum likelihood estimate is
consistent, let $\ell_{k,n}(x)$ denote the log likelihood at $x$ for
arm $k$'s first $n$ observations. By \eqref{eq:reward-density} and
\eqref{eq:one-arm-kl},
\[
  \frac{\ell_{k,n}(x)-\ell_{k,n}(\theta_k)}{n}
  =-\KL(\nu_{\theta_k},\nu_x)
   +\langle x-\theta_k,\overline{\suf}_{k,n}-\nabla\logpart(\theta_k)\rangle.
\]
The last term tends to zero uniformly in $x$ by compactness
and the arm-wise strong law. The limiting function is continuous and
uniquely maximized at $\theta_k$, so every maximizer converges to $\theta_k$.
For any consistent estimates, the strong law and continuity of
$\nabla\logpart$ give, almost surely,
\[
  s_k(t)=
  \overline{\suf}_{k,N_k(t)}-\nabla\logpart(\htheta_k(t))
  \longrightarrow
  \nabla\logpart(\theta_k)-\nabla\logpart(\theta_k)=0.
\]
Let $R$ be the diameter of the enclosing box.
Since $\sum_k N_k(t)=t-1$, \eqref{eq:box-likelihood-correction} gives
\begin{equation}
  0\leq\frac1t\sum_k B^{\rm box}_k(t)
  \leq R\max_k\norm{s_k(t)}\frac{t-1}{t}
  \longrightarrow0.
  \label{eq:audit-correction-growth}
\end{equation}
This proves sublinear growth of the box correction, not logarithmic
growth. A sufficient additional condition for the latter is a bound
$\norm{s_k(t)}\leq c_s\log(1+n)/n$ for every $k,t$ with $n=N_k(t)\geq1$,
where $c_s<\infty$ on a common probability-one event. It gives
\begin{equation}
  \sum_k B^{\rm box}_k(t)
  \leq Rc_s\sum_k\log(1+N_k(t))
  \leq Rc_sK\log t.
  \label{eq:audit-residual-threshold}
\end{equation}
When $\overline B_k(t)$ is a certified upper bound on
the box correction, write $e_k(t):=\overline B_k(t)-B^{\rm box}_k(t)\geq0$
for its numerical error. Then
\[
 c_{\mathrm{half},\delta}(t)
 \leq\log(1/\delta)+\frac{Kd}{2}\log t-K\log c_\rho
     +\sum_k B^{\rm box}_k(t)+\sum_k e_k(t).
\]
With \eqref{eq:audit-correction-growth}, the threshold is
$o(t)$ for fixed $\delta$ if $\sum_k e_k(t)=o(t)$.
With \eqref{eq:audit-residual-threshold}, the logarithmic bound
\eqref{eq:threshold-growth} holds if
$\sum_k e_k(t)=O(\log(1+t))$.

\subsection{Thresholds used in the experiments}
\label{app:experimental-threshold-growth}
\label{app:extra-numerics-stopping}

We describe the two certified stopping thresholds used in the three
experiments and show when they satisfy the termination condition $c_\delta(t)=o(t)$ in \eqref{eq:termination-conditions}.
For this limit we fix $\delta$ and suppose if sampling continues,
each arm is sampled infinitely often and the numerical estimate used
for each arm converges almost surely to its true parameter.

Here $t$ is the total number of observations, including initialization, and
$n_k=N_k(t+1)$ is the number from arm $k$. We plot the mean stopping count over 100 independent runs against
$\log_{10}(1/\delta)$ for $\delta\in\{10^{-1},10^{-2},10^{-3},10^{-4},10^{-5}\}$.
In the two experiments with unknown variances, the error bars extend 1.96
standard errors on either side of the mean.
Appendix~\ref{app:stopping-experiment-instances} gives the parameter ranges,
Oracle allocations, and stopping rules for the comparison methods.

\subsubsection{Synthetic Gaussian and lognormal call-center experiments}

In both experiments of Section~\ref{sec:stopping-unknown-variances},
the variances are unknown. We use the observed Gaussian rewards directly in
the synthetic experiment and the transformed service durations $X=-\log D$
in the call-center experiment. After $t$ observations, TaS-P, Oracle, and
Uniform stop if the certified lower bound on the minimum KL cost over all
alternatives reaches or exceeds the stopping threshold. In the round
notation of Algorithm~\ref{alg:main}, this threshold is $c_\delta(t+1)$.
We compute it as a certified upper bound on
\begin{equation}
  \beta_t=\log(1/\delta)+
    \sum_k\bigl[\ell_k(\htheta_k(t+1))-\log m_k+B_k(t+1)\bigr].
  \label{eq:experimental-nig-threshold}
\end{equation}
Here $\ell_k=\ell_{k,n_k}$ is the Gaussian log likelihood of the $n_k$
observations from arm $k$, and $\htheta_k(t+1)$ is its fitted parameter.
The marginal likelihood $m_k$ is the joint Gaussian likelihood of these
observations averaged over all possible values of the arm's mean $\mu$
and variance $v>0$. The \emph{prior} is the probability distribution on
$(\mu,v)$ that specifies the weights in this average. We choose it before
sampling.
Equation~\eqref{eq:experimental-nig-threshold} uses the
same calibration argument as \eqref{eq:calibrated-threshold}. For the uniform
prior used there, \eqref{eq:arm-mixture-lower} bounds the difference between
the fitted and marginal log likelihoods by $\tfrac d2\log(n_k+1)-\log c_\rho$.
Here we compute that difference, $\ell_k(\htheta_k(t+1))-\log m_k$, directly
for the prior used in the experiment.

For each experiment, the prior gives equal weight to twelve
normal--inverse-gamma distributions. In each, $v$ has an inverse-gamma
distribution with shape 2 and one of four scales, $0.01$, $0.1$, $1$, or $3$.
Given $v$, the mean $\mu$ has distribution $\mathcal N(m_0,v/0.01)$.
We pair each scale with all three values of $m_0$ in the experiment.
These are $-1,0,1$ for the synthetic Gaussian experiment and $-6,-5,-4$
for the call-center experiment.

To compute the likelihood correction $B_k(t+1)$
defined in Appendix~\ref{app:threshold-growth}, it suffices to check the four
corners of the arm's $(\mu,\sigma)$ box. For fixed $\sigma$, the expression
being maximized is affine in $\mu$, so a maximum occurs at an endpoint.
At either endpoint it is affine in $1/\sigma^2$, so a corner attains the
maximum. We use Arb interval arithmetic to bound the entire threshold in
\eqref{eq:experimental-nig-threshold} from above.
Appendix~\ref{app:winner-probability-certification} gives the stopping certificate.

\paragraph{Calibration and growth.}
Under the true parameter $\theta$, the product of the
arm-wise mixture likelihood ratios,
$\mathcal M_t=\prod_k m_k/\exp\{\ell_k(\theta_k)\}$, is a nonnegative
martingale starting at one under predictable sampling. Since
$\log\mathcal M_t=\sum_k[\log m_k-\ell_k(\theta_k)]$, summing
\eqref{eq:center-lower} and substituting \eqref{eq:experimental-nig-threshold}
gives
\begin{equation}
  \sum_k n_k\KL(\nu_{\htheta_k(t+1)},\nu_{\theta_k})
  \leq \log\mathcal M_t+\beta_t-\log(1/\delta).
  \label{eq:experimental-nig-calibration}
\end{equation}
If the KL cost at the true parameter reaches $\beta_t$,
then $\mathcal M_t\geq1/\delta$. Ville's inequality bounds the probability
of this event at any time by $\delta$.

For fixed $\delta$, the prior density in natural coordinates
is bounded below by a positive constant on a neighborhood of the admissible
parameters. Applying the argument of \eqref{eq:arm-mixture-lower} with
$d=2$ gives $\ell_k(\htheta_k(t+1))-\log m_k\leq\log(n_k+1)+O(1)$.
Consistency gives $\sum_k B_k(t+1)=o(t)$ almost surely by the argument
of \eqref{eq:audit-correction-growth}. These bounds give
$\limsup_{t\to\infty}\beta_t/t\leq0$. By \eqref{eq:experimental-nig-calibration},
$\beta_t\geq\log(1/\delta)-\log\sup_s\mathcal M_s$, and this lower bound
is finite almost surely by Ville's inequality. Hence $\beta_t=o(t)$.
The computed upper bound is also $o(t)$ if the total amount added for
numerical error is $o(t)$.

\subsubsection{Gaussian experiment with known variances}

\paragraph{TaS-P (Ours).}
In Section~\ref{sec:stopping-aligned-objectives}, the KL cost
at a candidate mean vector $u$ is
\[
Q_t^{\mathrm{known}}(u)=\sum_k n_k(\widehat\mu_k-u_k)^2/(2\sigma_k^2).
\]
To calibrate the threshold, we average the likelihood ratio for arm $k$
over candidate means using a Gaussian distribution centered at the true
mean $\mu_k$. We set its variance to $\sigma_k^2/10$, one tenth of the
known reward variance of arm $k$. This choice gives the nominal threshold
\[
  \beta_t^{\mathrm{known}}=
  \left(1+\frac{10}{\min_k n_k}\right)
  \left[\log(1/\delta)+\frac12\sum_k\log(1+n_k/10)\right].
\]
The computation also accounts for the difference between
the stored mean estimate $\widehat\mu_k$ and the exact sample mean clipped
to $[-1,1]$, denoted by $\mu_k^*$. We use Arb interval arithmetic to
bound $\beta_t^{\mathrm{known}}$ and the squared discrepancy $e_t$ from above, then round
their combined threshold upward. This gives
\[
  b_t^{\mathrm{known}}\ \geq\ \bigl(\sqrt{\beta_t^{\mathrm{known}}}+\sqrt{e_t}\bigr)^2,
  \qquad e_t=\sum_k\frac{n_k(\widehat\mu_k-\mu_k^*)^2}{2\sigma_k^2}.
\]
After successful certification, the rule reports the implemented
threshold $b_t^{\mathrm{known}}$ as its lower bound on the KL cost of an alternative
(Appendix~\ref{app:winner-probability-certification}).

\paragraph{Calibration and growth.}
Write $\overline X_k$ for the sample mean and $Z$ for the
candidate mean minus $\mu_k$. Under the mixing distribution,
$Z\sim\mathcal N(0,\sigma_k^2/10)$. Completing the square gives the
one-arm mixture likelihood ratio
\[
  \begin{aligned}
    M_{k,n_k}
      &=\E_Z\!\left[\exp\!\left\{\frac{n_k}{\sigma_k^2}
          \left(Z(\overline X_k-\mu_k)-\tfrac12 Z^2\right)\right\}\right]\\
      &=(1+n_k/10)^{-1/2}
          \exp\!\left\{\frac{n_k}{n_k+10}
          \frac{n_k(\overline X_k-\mu_k)^2}{2\sigma_k^2}\right\}.
  \end{aligned}
\]
The product $\mathcal M_t=\prod_k M_{k,n_k}$ is a
nonnegative martingale starting at one. Let $S_t^*=\sum_k
n_k(\mu_k^*-\mu_k)^2/(2\sigma_k^2)$ be the cost at the exact clipped
means. Since $\mu_k\in[-1,1]$, clipping gives
$|\mu_k^*-\mu_k|\le|\overline X_k-\mu_k|$. Taking logarithms yields
\[
  \log\mathcal M_t
    \ge\frac{S_t^*}{1+10/\min_j n_j}-\frac12\sum_k\log(1+n_k/10).
\]
If $Q_t^{\mathrm{known}}(\mu)\ge b_t^{\mathrm{known}}$, the triangle
inequality for the weighted Euclidean norm gives
$\sqrt{S_t^*}\ge\sqrt{Q_t^{\mathrm{known}}(\mu)}-\sqrt{e_t}\ge\sqrt{\beta_t^{\mathrm{known}}}$.
Substituting $\beta_t^{\mathrm{known}}$ in the last display gives
$\log\mathcal M_t\ge\log(1/\delta)$. Ville's inequality bounds the
probability of such a crossing at any time by $\delta$.

For fixed $\delta$, the ten initial observations per arm give
$\beta_t^{\mathrm{known}}=O(\log(1+t))$. The exact clipped sample mean converges
to the true mean almost surely by the strong law. For the stored numerical mean, the assumption in
the first paragraph of Appendix~\ref{app:experimental-threshold-growth}
is that $\widehat\mu_k\to\mu_k$ almost surely as $n_k\to\infty$.
Since $\sum_k n_k=t$, this gives $e_t/t\to0$.
The inequality $(\sqrt{a}+\sqrt{b})^2\leq2(a+b)$ for $a,b\geq0$ then
gives $b_t^{\mathrm{known}}=o(t)$ if the amounts added when bounding $\beta_t^{\mathrm{known}}$,
$e_t$, and the final expression are each $o(t)$.

At initialization, $n_k=10$ for every arm, so
$\beta_{10K}^{\mathrm{known}}=2[L_\delta+(K/2)\log 2]$, where $L_\delta=\log(1/\delta)$.
Thus even the nominal threshold fails the uniform bound
\eqref{eq:threshold-growth}. At round $t_{\delta,c}$ in
\eqref{eq:threshold-at-log-rounds}, however, the observation count is
$s=t_{\delta,c}-1=\lceil cL_\delta\rceil$. On a common continuation
with every arm sampled infinitely often and consistent stored estimates,
$\min_k n_k\to\infty$ and $\sum_k n_k=s$. Hence, almost surely,
\[
  \frac{\beta_s^{\mathrm{known}}}{L_\delta}
  =\left(1+\frac{10}{\min_k n_k}\right)
   \left(1+\frac{\sum_k\log(1+n_k/10)}{2L_\delta}\right)\to1,
  \qquad \frac{e_s}{L_\delta}=\frac{e_s}{s}\frac{s}{L_\delta}\to0.
\]
It follows that $b_s^{\mathrm{known}}/L_\delta\to1$ if the total amount
added to $(\sqrt{\beta_s^{\mathrm{known}}}+\sqrt{e_s})^2$ for numerical error is
$o(L_\delta)$ along these rounds as $\delta\to0$. This verifies the
threshold condition \eqref{eq:threshold-at-log-rounds}.

\section{Computational and implementation details}
\label{sec:computation}

Here we describe how we compute a lower bound on
the stopping statistic in \eqref{eq:full-glr-statistic} and how the
accuracy and cost of this calculation depend on the size of the boxes.

\subsection{Computing the stopping statistic}
\label{app:compute-certificate}

At checking round $t$, let $b=\ha_t$ be the current
recommendation. Let $\mathcal B_t$ be the boxes covering $\ThetaSet_0$ in
Section~\ref{sec:stopping-rule}, each restricted to the parameter space.

\emph{1. Retain the boxes where a challenger could tie or win.}
For each challenger $m\ne b$ and joint parameter $\lambda\in\ThetaSet_0$,
let $G_{m,b}(\lambda)=\Pwin_m(\lambda)-\Pwin_b(\lambda)$ be the difference
in winner probabilities defined in \eqref{eq:winner-prob-int}. On each box
$B\in\mathcal B_t$, compute an upper bound $\overline G_{m,b}(B)$ on this
gap and retain the boxes for which the bound is nonnegative,
\[
  \overline G_{m,b}(B)\geq \sup_{\lambda\in B}G_{m,b}(\lambda),
  \qquad
  \mathcal B_{m,t}^{\mathrm{act}}
    =\{B\in\mathcal B_t : \overline G_{m,b}(B)\geq0\}.
\]
A strictly negative bound rules out a tie or win throughout the box.
We can bound the gap by interval arithmetic with validated quadrature,
or by bounding it at the center and using a Lipschitz bound for its
variation across the box. If both bounds are available, we take the smaller one.

\emph{2. Bound the KL cost on the retained boxes.}
After $t-1$ observations, the KL cost per observation and its lower bound
on a retained box $B$ satisfy
\[
  \ell_t(\lambda)=\frac{1}{t-1}\sum_{k=1}^K N_k(t)
      \KL\!\left(\nu_{\htheta_k(t)},\nu_{\lambda_k}\right),
  \qquad
  \underline\ell_t(B)\leq\inf_{\lambda\in B}\ell_t(\lambda).
\]
We take the largest available lower bound on each box. Zero is always
valid. Taking the minimum first over retained boxes and then over challengers
gives the certified lower bound on \eqref{eq:full-glr-statistic},
\[
  \underline{\Lambda}_m(t)
     =(t-1)\max\!\left\{0,\min_{B\in\mathcal B_{m,t}^{\mathrm{act}}}
                            \underline\ell_t(B)\right\},
  \qquad
  0\leq\underline{\Lambda}(t)
     =\min_{m\ne b}\underline{\Lambda}_m(t)\leq\Lambda(t).
\]
The algorithm stops if $\underline{\Lambda}(t)\geq c_\delta(t)$.
For the Gaussian and lognormal experiments, Appendix~\ref{app:winner-probability-certification}
shows how we bound each challenger's winner-probability gap from above
and the KL cost from below on each box.

\subsection{Box refinement and computational cost}
\label{app:mesh-cost}

\emph{Accuracy of the lower bound.}
Choose positive tolerances $\eta_t\rightarrow0$. At each checking
round $t$, let $b=\ha_t$ and refine the boxes and numerical bounds from
Appendix~\ref{app:compute-certificate}. Report $\underline{\Lambda}(t)$
once the following inequalities hold for each challenger $m\ne b$.
The first line defines the box diameter using Euclidean distance.
\[
\begin{aligned}
  \operatorname{diam}(B)
    &=\sup_{\lambda,\lambda'\in B}\|\lambda-\lambda'\|_2
      \leq\eta_t
    && (B\in\mathcal B_t),\\
  0 &\leq \overline G_{m,b}(B)-\sup_{\lambda\in B}G_{m,b}(\lambda)
      \leq\eta_t
    && (B\in\mathcal B_t),\\
  0 &\leq \inf_{\lambda\in B}\ell_t(\lambda)-\underline\ell_t(B)
      \leq\eta_t
    && (B\in\mathcal B_{m,t}^{\mathrm{act}}).
\end{aligned}
\]

For arms $m\ne b$, let
$F_{m,b}=\{\lambda\in\ThetaSet_0:G_{m,b}(\lambda)\geq0\}$ be the feasible
set. It is nonempty because all arms can have the same distribution.
Among parameters with gap at least $-\eta$, the largest distance to the corresponding feasible set is
\[
  r(\eta)=\max_{b\in[K]}\max_{m\ne b}
    \sup_{\substack{\lambda\in\ThetaSet_0\\G_{m,b}(\lambda)\geq-\eta}}
      \operatorname{dist}(\lambda,F_{m,b}),\qquad
  \operatorname{dist}(\lambda,F_{m,b})=\inf_{u\in F_{m,b}}\|\lambda-u\|_2.
\]
As $\eta\rightarrow0$, compactness of $\ThetaSet_0$ and continuity
of $G_{m,b}$ imply that every limit point of parameters with gap at least
$-\eta$ belongs to $F_{m,b}$. Since there are finitely many pairs,
$r(\eta)\rightarrow0$. Each retained box contains a point with gap
at least $-\eta_t$, because $\overline G_{m,b}(B)\geq0$.
Its diameter is at most $\eta_t$, so each point of the box is
within $\eta_t+r(\eta_t)$ of the feasible set for this pair.

Let $\omega(s)$ bound the change in $\ell_t$ between two
parameters at distance at most $s$, uniformly over $t$. We may take
$\omega(s)\rightarrow0$ as $s\rightarrow0$ because the one-arm KL
divergence in \eqref{eq:one-arm-kl} is uniformly continuous on the
compact parameter set and the weights $N_k(t)/(t-1)$ sum to one.
For each retained box $B$, the distance bound and the
numerical tolerance for its KL cost give
\[
  \begin{aligned}
    \underline\ell_t(B)
      &\ge\inf_{\lambda\in B}\ell_t(\lambda)-\eta_t\\
      &\ge\inf_{u\in F_{m,b}}\ell_t(u)
        -\omega\!\left(\eta_t+r(\eta_t)\right)-\eta_t .
  \end{aligned}
\]
Taking the minimum over retained boxes and then over
challengers gives the first limit in \eqref{eq:termination-conditions},
\[
  0\leq
    \frac{\Lambda(t)-\underline{\Lambda}(t)}{t-1}
    \leq \omega\!\left(\eta_t+r(\eta_t)\right)+\eta_t
    \longrightarrow0 \qquad (t\rightarrow\infty).
\]

\emph{Computational cost.}
Dividing each of the $Kd$ coordinates of a bounding rectangle into $J$
equal intervals gives $J^{Kd}$ boxes before restriction to $\ThetaSet_0$.
Checking every box for each challenger therefore requires at most
$(K-1)J^{Kd}$ checks. Halving the mesh width in every coordinate
multiplies the number of grid boxes by $2^{Kd}$. The experimental search
refines selected boxes as described in Appendix~\ref{app:winner-probability-certification}.

Apart from certification, the approximate cost of
computing the allocation is $O(K^2(n_q+d^2+n_{\mathrm{iter}}))$ for a
low-dimensional implementation with quadrature order $n_q$ and
$n_{\mathrm{iter}}$ first-order solver iterations costing $O(K^2)$ each.
This estimate depends on the cost of computing the gradients and Fisher
information in the chosen family. The experiments in Section~\ref{sec:numerical-results}
report the number of observations used by each sampling rule.

\section{Additional numerical details}
\label{app:extra-numerics}

Appendix~\ref{app:experimental-threshold-growth} gives the
certified thresholds and explains how we summarize stopping times in the experiments
of Sections~\ref{sec:stopping-unknown-variances} and~\ref{sec:stopping-aligned-objectives}.

\subsection{Experimental setup}
\label{app:stopping-experiment-instances}

All experiments involve $K=5$ arms. Each run begins with ten
round-robin passes over the arms, yielding ten initial observations
per arm. Throughout this appendix, $t$ denotes the total number of
observations, including these 50 initial observations, and $n_k=N_k(t+1)$
is the number drawn from arm $k$. All logarithms
are natural unless explicitly written as $\log_{10}$.

To compute the LF allocation in \eqref{eq:lf-allocation},
we evaluate the winner probabilities in \eqref{eq:winner-prob-int} and
their gradients by Gauss--Hermite quadrature. In the lognormal call-center
experiment, we use the transformed service durations $X=-\log D$.
We increase the quadrature order until the probabilities, gradients, and
allocation are stable at the precision used in the experiment. We check the
gradients against the score identity in \eqref{eq:score-gradient-proof}.
We solve the allocation problem from several starting points and check the
Karush--Kuhn--Tucker conditions at the solution.

In the experiment on sampling proportions and gap estimation
(Figures~\ref{fig:sampling-proportions} and~\ref{fig:winner-gap-estimates}),
the five Gaussian arms have unknown variances. Their means and standard
deviations are
\(
\mu
=(0.50,\,0.40,\,-0.10,\,-0.40,\,-0.70),
\)
and 
\(
\sigma
=(0.10,\,1.50,\,1.00,\,1.10,\,1.50).
\)
Each arm is parameterized by $(\mu_k,\sigma_k)$, with parameter
space $[-1,1]\times[0.10,1.50]$. Arm~1 has the largest mean,
whereas arm~2 has the largest winner probability. In arm order,
the winner probabilities are approximately
\[
(0.24021,\,0.37690,\,0.14801,\,0.10800,\,0.12688),
\]
giving $P_2-P_1\approx0.13669$.
The synthetic Gaussian stopping-time experiment uses the same
arm distributions, parameter bounds, and Oracle weights
(Appendix~\ref{app:extra-numerics-sampling}).

In the Gaussian experiment with known variances, we use
the same mean vector and set the standard deviations to
\(
(0.20,\,0.80,\,0.20,\,0.20,\,0.20).
\)
The mean parameter space is $[-1,1]$ for each arm. At this instance, arm~1
maximizes both the mean and the winner probability, so mean-based
and winner-probability-based identification have the same correct
answer. The Oracle weights for the winner-probability
objective, computed at the true parameter, are approximately
$(0.20790,0.77929,0.01205,0.00052,0.00024)$.

The Chernoff variants of TaS-P, Oracle, and Uniform,
as well as Classical TaS and BT2, use the threshold
$\log(4/\delta)+1.1\log(t+1)$. For each challenger, the Chernoff variants
use sequential least squares programming and Gauss--Hermite estimates of
the winner probabilities to minimize the Gaussian KL cost over $[-1,1]^5$
subject to the challenger tying or beating the recommendation. The three
starting points are the current estimate, an extreme point favoring the
challenger, and the estimate with the leader and challenger means exchanged.
The methods stop if at least one candidate passes the numerical feasibility
check and the smallest cost among those retained reaches the threshold.
Both TaS-P variants use the LF allocation and cumulative C-Tracking with a
vanishing exploration floor.

Classical TaS and BT2 stop when the empirical mean leader
$a$ has a pairwise statistic
$(\widehat\mu_a-\widehat\mu_j)^2/[2(\sigma_a^2/n_a+\sigma_j^2/n_j)]$
at least as large as the common threshold for every $j\ne a$. BT2 uses independent Gaussian priors with mean zero
and variance $\sigma_k^2/0.01$. It draws each arm's mean from its posterior
restricted to $[-1,1]$ and samples one of the two arms with the largest
draws with equal probability. LUCB centers each confidence interval at
the empirical mean and uses radius
$\sigma_k\sqrt{(2/n_k)\log(\pi^2 K n_k^2/(3\delta))}$. It stops when the
leader's lower endpoint strictly exceeds every challenger's upper endpoint.
Otherwise it samples the leader and the challenger with the largest upper
endpoint once each. All comparison methods use ordinary floating-point
arithmetic.

For the semi-synthetic lognormal call-center experiment,
we use records from the Technion ``Anonymous Bank'' dataset for 1999.
We retain calls with type \texttt{PS}, outcome \texttt{AGENT}, and
service duration $D$ satisfying $10<D\leq3600$ seconds. The five
selected agents contribute 31,958 records in total.

For each agent, we transform the observations as $X=-\log D$ and
fit a Gaussian distribution by maximum likelihood. The fitted mean
is the sample mean, and the fitted variance is the sum of squared
deviations from that mean divided by the number of observations
for the agent. During simulation, we draw $X$ from the fitted
Gaussian distribution of the corresponding arm and set
$D=\exp(-X)$. Having the shortest service duration is therefore
equivalent to having the largest value of $X$.

The algorithms operate on the $X$ scale, using the
$(\mu_k,\sigma_k)$ parameterization with per-arm parameter space
$[-6,-4]\times[0.50,1.00]$. The fitted parameters and winner
probabilities are reported in Table~\ref{tab:call-center-instance}.
The Oracle weights are approximately
$(0.42236,0.39430,0.07591,0.05446,0.05297)$.

\begin{table}[t]
\centering
\small
\caption{Parameters of the semi-synthetic call-center instance.
The last column gives the probability that the arm has the
shortest service duration under the fitted model.}
\label{tab:call-center-instance}
\begin{tabular}{clrrrr}
\hline
Arm & Agent & Records
& Mean of $X$ & Std.\ dev.\ of $X$
& Winner probability \\
\hline
1 & GELBER & 2,814  & $-4.66345$ & $0.96809$ & $0.34577$ \\
2 & TOVA   & 11,797 & $-4.81881$ & $0.76455$ & $0.23418$ \\
3 & BRUHI  & 1,129  & $-5.05270$ & $0.79515$ & $0.15790$ \\
4 & AVNI   & 15,206 & $-5.18149$ & $0.83199$ & $0.13126$ \\
5 & MOTI   & 1,012  & $-5.13618$ & $0.77944$ & $0.13089$ \\
\hline
\end{tabular}
\end{table}

\subsection{Sampling rules for the fixed-budget experiment}
\label{app:extra-numerics-sampling}

We run each sampling rule 100 times, with stopping
disabled and a budget of 4,000 observations per run. In each nonoverlapping
window of 250 observations, we record the proportion drawn from each arm.
At the end of each window, we use the maximum likelihood estimates
from all observations so far to compute the gap $\widehat P_2-\widehat P_1$
between arms~2 and~1. We average each quantity across runs.

Before each adaptive draw, TaS-P recomputes the local Fisher
allocation in \eqref{eq:lf-allocation} and uses C-Tracking
with the vanishing exploration floor in Section~\ref{sec:sampling-rule}.
Uniform selects an arm with the fewest observations. Oracle samples arms
independently using fixed weights obtained by numerically maximizing
\eqref{eq:exact-information-rate} at the true parameter. In arm order,
these weights are approximately
$(0.06926,\,0.66954,\,0.10454,\,0.08350,\,0.07316)$.

LUCB-P takes the arm with the largest estimated winner probability
as the leader. Among the remaining arms, it selects the one with the largest
upper bound on its winner probability as the challenger. It samples the
leader and then the challenger once each. For an arm with $n\geq2$ observations,
we form equal-tailed confidence intervals for its mean and variance using
Student's $t$ and chi-squared distributions, respectively, each with $n-1$
degrees of freedom and error level $\alpha_n=0.05/[2Kn(n-1)]$. We take
square roots of the variance endpoints and intersect the resulting intervals
for the mean and standard deviation with their parameter ranges. To bound
each winner probability, we divide $[0,1]$ in the Gaussian quantile integral
of Appendix~\ref{app:winner-probability-certification} into 513 equal intervals.
On each interval, we bound the integrand over these parameter ranges.
We then average the lower and upper bounds separately across intervals.

BT2-P uses independent priors across arms. For arm $k$,
the variance $v_k=\sigma_k^2$ has an inverse-gamma prior with shape $2$
and scale $0.5$, and $\mu_k\mid v_k\sim\mathcal N(0,v_k/0.01)$.
At each round, BT2-P draws once from the joint posterior restricted to
the model parameter space. It computes all winner probabilities from this
draw and samples one of the two arms with the largest probabilities,
each with probability one half.

\subsection{Stopping certificates for Gaussian and lognormal arms}
\label{app:winner-probability-certification}

The stopping check uses the box search of
Appendix~\ref{app:compute-certificate} with the parameter ranges in
Appendix~\ref{app:stopping-experiment-instances}. Write $\mathcal G$ for
the joint parameter box in mean and standard deviation coordinates.
For $\lambda=((\mu_k,\sigma_k))_{k=1}^K\in\mathcal G$, arm $k$ has law
$\mathcal N(\mu_k,\sigma_k^2)$. The substitution
$u=\Phi((x-\mu_i)/\sigma_i)$ in \eqref{eq:winner-prob-int} gives
\begin{equation}
  P_i(\lambda)=\int_0^1\prod_{k\ne i}\Phi\!\left(
    \frac{\mu_i+\sigma_i\Phi^{-1}(u)-\mu_k}{\sigma_k}
  \right)\,\mathrm{d}u,
  \label{eq:gaussian-quantile-probability}
\end{equation}
where $\Phi$ is the standard normal distribution function.
For the lognormal experiment, we use the same formula on the Gaussian
scale $X=-\log D$.

Let $X_{k,i}$ be the $i$th observation from arm $k$ on the Gaussian scale.
Write $S_{1,k}=\sum_{i=1}^{n_k}X_{k,i}$ and
$S_{2,k}=\sum_{i=1}^{n_k}X_{k,i}^2$ for the sum and the sum of squares.
For an interval $[a,b]$, write $\Pi_{[a,b]}(x)=\min\{b,\max\{a,x\}\}$
for the projection of $x$ onto $[a,b]$.
When the mean and standard deviation are constrained to
$[\mu_-,\mu_+]$ and $[\sigma_-,\sigma_+]$, respectively,
the exact Gaussian maximum likelihood estimates satisfy
\[
  \begin{aligned}
    \mu_k^*&=\Pi_{[\mu_-,\mu_+]}(S_{1,k}/n_k),\\
    (\sigma_k^*)^2&=\Pi_{[\sigma_-^2,\sigma_+^2]}\!\left(
      \frac{\max\{0,S_{2,k}-2\mu_k^* S_{1,k}+n_k(\mu_k^*)^2\}}{n_k}
    \right).
  \end{aligned}
\]
The algorithm stores numerical approximations
$(\widehat\mu_k,\widehat\sigma_k)$ to
$(\mu_k^*,\sigma_k^*)$. For known variances, it uses the given $\sigma_k$
and approximates only $\mu_k^*=\Pi_{[-1,1]}(S_{1,k}/n_k)$.
Appendix~\ref{app:experimental-threshold-growth} gives the threshold
corrections for the stored estimates.

The numerical winner-probability recommendation maximizes
the Gauss--Hermite estimates, with ties broken by the smallest arm index.
Mean-based methods select the arm with the largest estimated mean.
A certified check requires a candidate $i_t$ whose lower bound on winner
probability at the fitted parameters exceeds every other arm's upper bound.
On such a check, $i_t=\ha_{t+1}$ because $t$ observations have been
collected and $i_t$ is the unique winner at the fitted parameters.
Hold this candidate, the estimates, and the sample counts fixed. Let
$\mathcal A_j=\{\lambda\in\mathcal G:P_j(\lambda)\geq P_{i_t}(\lambda)\}$
for each challenger $j\ne i_t$. Write $Z_t=\Lambda(t+1)$ for the exact
statistic in \eqref{eq:full-glr-statistic} after $t$ observations. Then
\[
  Z_t=\min_{j\ne i_t}\inf_{\lambda\in\mathcal A_j}Q_t(\lambda),
  \qquad Q_t(\lambda)=\sum_{k=1}^K n_k\,
    \KL\!\left(\mathcal N(\widehat\mu_k,\widehat\sigma_k^2),
               \mathcal N(\mu_k,\sigma_k^2)\right).
\]

For the two experiments with unknown variances, let $b_t$
be the computed upper bound on the threshold in
\eqref{eq:experimental-nig-threshold}. We check each challenger as follows.
\begin{enumerate}
\item Start with the full parameter box. To subdivide,
select the queued box with the smallest KL lower bound. If its intervals
for arm $k$ are $[l_{\mu,k},u_{\mu,k}]$ and $[l_{\sigma,k},u_{\sigma,k}]$,
their scaled widths are $ \frac{\sqrt{n_k}}{\widehat\sigma_k}(u_{\mu,k}-l_{\mu,k})$ and
$ \sqrt{2n_k}\log\frac{u_{\sigma,k}}{l_{\sigma,k}}$.
Split the coordinate with the largest scaled width, using the arithmetic
midpoint for a mean and the geometric midpoint for a standard deviation.
Choose numerical endpoints so the two children cover the parent box.

\item On each quantile interval in
\eqref{eq:gaussian-quantile-probability}, bound the integrand over that
interval and the parameter box $B$. Sum the lower and upper bounds
separately, weighting by interval length and including both endpoint
intervals. The normal distribution tables use validated density intervals,
trapezoidal error bounds, and Mills tail bounds. We round bounds on the
distribution function and its quantiles outward. The resulting bounds
$\underline P_i(B)$ and $\overline P_i(B)$ hold throughout $B$.
Discard $B$ as infeasible only if $U_{j,B}<0$, where outward rounding gives
\[
  U_{j,B}\geq\overline P_j(B)-\underline P_{i_t}(B)
    \geq\sup_{\lambda\in B}\{P_j(\lambda)-P_{i_t}(\lambda)\}.
\]

\item To bound $Q_t$ from below, minimize the Gaussian KL
divergence on each arm's intervals. For a candidate mean $u$ and
standard deviation $s$, the divergence from the fitted distribution is
\[
  \KL\!\left(\mathcal N(\widehat\mu_k,\widehat\sigma_k^2),
              \mathcal N(u,s^2)\right)
  =\log\frac{s}{\widehat\sigma_k}
    +\frac{\widehat\sigma_k^2+(\widehat\mu_k-u)^2}{2s^2}-\frac12.
\]
For fixed $s$, the cost is smallest at the mean closest to
$\widehat\mu_k$. For fixed $u$, its derivative in $s$ is
$[s^2-\widehat\sigma_k^2-(\widehat\mu_k-u)^2]/s^3$, which changes sign
from negative to positive. Thus the minimizers on the box are
\[
  u_k^*=\Pi_{[l_{\mu,k},u_{\mu,k}]}(\widehat\mu_k),\qquad
  s_k^*=\Pi_{[l_{\sigma,k},u_{\sigma,k}]}\!\left(
          \sqrt{\widehat\sigma_k^2+(\widehat\mu_k-u_k^*)^2}\right).
\]
We enclose these minimizers and the corresponding divergences using
interval arithmetic. We round the products with $n_k$ and their sum
downward and take the maximum with zero. This gives
$0\leq q_B\leq\inf_{\lambda\in B}Q_t(\lambda)$.
\item If $q_B\geq b_t$, remove $B$ from the queue and
count it at $b_t$ in the certificate. It may still contain feasible
alternatives. Let $\mathcal R_j$ contain all boxes still in the queue
and all unresolved boxes at the minimum mesh size. The reported bound is
\begin{equation}
  L_{t,j}=\min\!\left\{b_t,\inf_{B\in\mathcal R_j}q_B\right\},
  \qquad \underline Z_t=\min_{j\ne i_t}L_{t,j}\leq\min\{Z_t,b_t\},
  \label{eq:experimental-reported-bound}
\end{equation}
with $\inf\varnothing=+\infty$. Every alternative in $\mathcal A_j$ lies
in a box counted at $b_t$ or in a box in $\mathcal R_j$.
Once $L_{t,j}=b_t$ for every challenger, the search reports $b_t$ and
sampling stops. If the box budget or minimum mesh size is reached with
an unresolved lower bound below $b_t$, sampling continues or the search
is refined. A verified feasible alternative with a KL cost upper bound
below $b_t$ also allows sampling to resume immediately.
\end{enumerate}

For the unknown-variance search, \eqref{eq:experimental-reported-bound}
caps the reported lower bound at the threshold. If $b_t/t\to0$ and
$Z_t/t\to d_*>0$ along continued checks, then
\[
  \frac{\min\{0,b_t\}}{t}\le\frac{\underline Z_t}{t}\le\frac{b_t}{t}\to0,
  \qquad
  \frac{Z_t-\underline Z_t}{t}\to d_*.
\]
An almost-sure termination proof for this search would
therefore need to show that a check eventually certifies a crossing.

In the Gaussian experiment with known variances, TaS-P
uses the quadratic KL cost $Q_t^{\mathrm{known}}$ and threshold $b_t^{\mathrm{known}}$ in
Appendix~\ref{app:experimental-threshold-growth}. The search first covers
all means with $Q_t^{\mathrm{known}}(u)<b_t^{\mathrm{known}}$ by a rectangle and verifies
a KL lower bound of at least $b_t^{\mathrm{known}}$ outside it. Inside the rectangle,
Gauss--Legendre integration bounds winner probabilities and their gradients,
accounting for integration remainders, Gaussian tails, and rounding errors.
Quadratic objective bounds and interval Lagrangian lower bounds are then
used to verify, for every $j\ne i_t$, that
\[
  \{u\in[-1,1]^5:P_j(u)\geq P_{i_t}(u),\ Q_t^{\mathrm{known}}(u)<b_t^{\mathrm{known}}\}
  =\varnothing.
\]
Only when all these sets are certified empty does TaS-P report
$\underline Z_t=b_t^{\mathrm{known}}$, stop, and return $i_t$. An incomplete check
leaves sampling in progress. The experimental code records the quadrature
orders, box budgets, and solver tolerances.

\end{document}